\documentclass[10pt,twocolumn]{article}
\usepackage[margin=0.72in,columnsep=0.24in]{geometry}
\usepackage{amsmath,amssymb,mathtools}
\usepackage{mathptmx}
\usepackage{booktabs,multirow,array,tabularx}
\usepackage{graphicx,xcolor}
\usepackage[numbers,sort&compress]{natbib}
\usepackage[colorlinks=true,linkcolor=blue!45!black,citecolor=blue!45!black,urlcolor=blue!45!black]{hyperref}
\usepackage{microtype}
\usepackage{enumitem}
\usepackage[font=small,labelfont=bf]{caption}
\usepackage{algorithm,algpseudocode}
\setlist{leftmargin=*,itemsep=1.5pt,topsep=2.5pt}

\newcommand{\method}{FourSight}
\newcommand{\Recover}{\textsc{Recover}}
\newcommand{\Reconcile}{\textsc{Reconcile}}
\newcommand{\Reweigh}{\textsc{Reweigh}}
\newcommand{\Reroll}{\textsc{Reroll}}

\newcommand{\SBias}{\textsf{Bias}}
\newcommand{\SSeed}{\textsf{Seed}}
\newcommand{\SNoise}{\textsf{Noise}}
\newcommand{\SRoll}{\textsf{Rollout}}

\newcommand{\E}{\mathbb{E}}
\newcommand{\Var}{\operatorname{Var}}

\newcommand{\ci}[2]{\,[{#1},\,{#2}]}

\definecolor{cBias}{HTML}{B8483B}
\definecolor{cSeed}{HTML}{23977A}
\definecolor{cNoise}{HTML}{2D4B7D}
\definecolor{cRoll}{HTML}{B5841C}

\title{\method{}: Foreseeing and Fixing the Four Sources of\\Lost Success in Imitation Policies}
\author{Yuefeng Shi$^{1}$ \quad Han Dong$^{2}$ \quad Ran Zhao$^{2}$ \quad Yichao Zhu$^{3}$ \quad Zhi Lu$^{1}$ \\ {\normalsize $^{1}$Tsinghua University \quad $^{2}$Tsing Standard \quad $^{3}$Ai$^{2}$ Robotics} \\ {\small \texttt{shi-yf21@mails.tsinghua.edu.cn} \quad \texttt{luzhi@tsinghua.edu.cn}}}
\date{Preprint, December 2026}

\begin{document}
\twocolumn[{\maketitle\vspace{-1.8em}
\begin{center}\includegraphics[width=\textwidth]{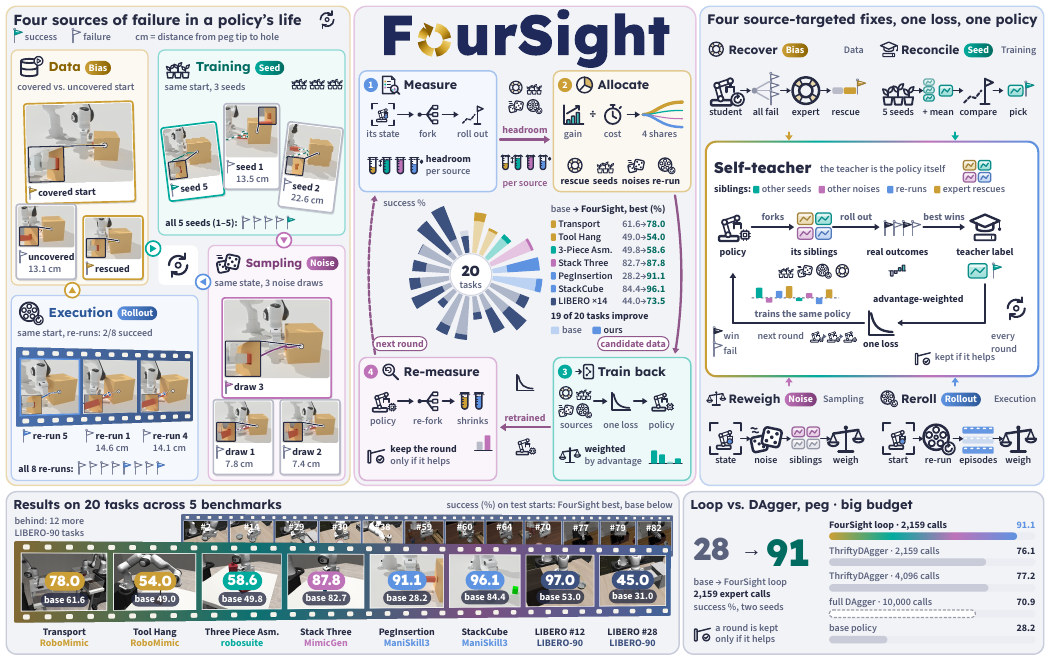}\par\vspace{0.2em}
\begin{minipage}{\textwidth}\captionof{figure}{\method{} at a glance. Left: at one state of the student's own episode, lost success is split into four sources, each measured by forking the simulator and continuing with the student. Centre: each round measures the remaining headroom of every source, splits the budget by calibrated gain per unit cost, trains one advantage-weighted objective, and keeps the new student only if it is better on development starts. Right: one candidate generator per source, drawn in the same colour. Bottom: benchmarks and base policies; results show each task at its highlighted budget, with the reference being the strongest published method with the same base policy and simulation budget (Table~\ref{tab:main}); ``same compute'' in the artwork means the same simulation budget---training extra seeds gives \method{} 2.2--2.3 times a baseline's GPU time on ManiSkill3 (Appendix~\ref{app:compute}). On LIBERO-90 the same-budget lead over Golden Ticket is not significant.}\label{fig:teaser}
\end{minipage}\end{center}\vspace{-0.6em}
\begin{center}\begin{minipage}{0.9\textwidth}\begin{abstract}
Where does a generative imitation policy lose success? We show that the answer has structure and can be measured on the policy's own states before any training. A new inference noise flips the outcome of 43\% of a diffusion policy's episodes; models trained on the same data fall into initialization basins up to 25 points apart; on 5\% of StackCube starts all five training seeds fail although the demonstrator solves 96\% of them; and chunk advantages do not carry over to neighbouring states (correlation 0.02).
We split lost success, operationally, into four sources along the life of a policy---\SBias{} in the data, \SSeed{} in training, \SNoise{} in sampling, \SRoll{} in execution---and measure what each can still return with simulator forks and held-out continuations. The dominant source changes from task to task.
\method{} turns this diagnosis into one objective: advantage-weighted maximum likelihood on the student's own states, where the four sources are four candidate generators (expert takeovers where every sibling fails, other training seeds, other noises per step or per episode, reruns) and advantages are Monte-Carlo estimates from real forks. Budget follows measured headroom per cost with leave-one-out calibration, a gate prevents regression, and deployment stays one network with single-pass inference.
With the same base policies and simulation budget as the strongest published method (training the extra seeds costs \method{} 2.2--2.3 times a baseline's GPU time on ManiSkill3), \method{} raises success from 61.6\% to 78.0\% on Transport and leads the best baseline by $+5.4$ to $+10.9$ points on five tasks across RoboMimic, robosuite/MimicGen and ManiSkill3 ($+24.2$ on peg insertion at four times the budget). On LIBERO-90 with $\pi_{0.5}$ it raises success from 44.0\% to 66.5\%, but its lead over Golden Ticket is not significant at the same budget ($+1.5\ci{-0.9}{+3.9}$; 9 tasks won, 5 lost) and is $+4.1\ci{+1.7}{+6.6}$ at twice the budget (9 won, 1 tied, 4 lost): evidence that the method transfers to a vision-language-action model rather than a clear win there. With an expert, it lifts peg insertion from 28.2\% to 84.4\% with 1{,}130 calls, $+17.8$ points over ThriftyDAgger-style selection and $+13.6$ over full DAgger with 10{,}000 calls.
\end{abstract}
\end{minipage}\end{center}\vspace{0.6em}}]

\section{Introduction}
\label{sec:intro}

Diffusion and flow-matching policies trained by imitation~\citep{chi2023diffusionpolicy,black2024pi0,pi2025pi05} are now a default way to learn manipulation from demonstrations, and they routinely stop at success rates of 30--80\% on tasks that their demonstrators solve almost always. This paper asks a question that comes before any fix: \emph{where, in the policy's own behaviour, is the missing success, and how much of it can still be recovered?}

Measured directly, the answer has structure. We fork the simulator at states that the policy itself visits and continue each alternative to the end of the episode with the policy. Four observations stand out.
First, much of the loss is luck at inference: rerunning the same diffusion policy from the same starts with a new noise stream flips the outcome of 43\% of episodes (Section~\ref{sec:exp-seed}).
Second, training runs that see the same data are not interchangeable: on peg insertion, the network initialization alone decides a basin, and the two models initialized with one seed reach 69\% while seven others lie between 44\% and 53\%, whatever their data order. The disagreement sits where demonstrations are sparse and multi-modal, not in the contact-rich insertion.
Third, some of the loss is shared by every run: on 52 of 1{,}000 StackCube starts all five seeds fail, while the demonstrator solves 96\% of exactly these starts.
Fourth, which action chunk is better is a local fact about the current policy: the advantage vector of a state correlates 0.02 with that of its nearest neighbour among 10{,}000 labelled states, and only 0.52--0.58 with itself once the policy improves (Section~\ref{sec:exp-scorer}). The useful signal therefore has to be measured online, on the student's own states.

We organize these observations into four sources of lost success that follow the life of a policy: \SBias{} in the \emph{data} (an error that every training run and sample we tried makes but an expert can undo), \SSeed{} in \emph{training} (which run produced the network), \SNoise{} in \emph{sampling} (which initial noise the sampler draws, per step or for a whole episode), and \SRoll{} in \emph{execution} (the luck of everything that happens afterwards). Each source defines a set of alternatives at a state, and the held-out gain of choosing well within that set---its \emph{headroom}---bounds the success that the source can return (Section~\ref{sec:sources}). Because the candidate sets are nested in order of cost, each source is the marginal gain of one more kind of intervention---an operational diagnostic, not a unique attribution of causes. Measured across six tasks, the dominant source differs from task to task: expert-recoverable \SBias{} carries 25 of about 40 points of headroom on ManiSkill3 peg insertion, whole-episode noise is worth 21 points on LIBERO-90, and on Tool Hang the pooled seeds are worse than the student, so that what the seeds offer can only be had by choosing among them, state by state, not by averaging them. The headroom also foresees which improvements will pay: widening a peg hole from 3 to 12\,mm drops the noise headroom from 2.73 to 0.17 points, and training on noise alternatives turns from $+16.7$ into $-8.3$.

\method{} turns this diagnosis into one method (Figure~\ref{fig:teaser}, Section~\ref{sec:method}). Its objective is advantage-weighted maximum likelihood on the student's own states; the four sources become four ways of generating candidates---expert takeovers where every sibling fails, chunks of other training seeds and of their step-averaged ensemble, other noises per step or per episode, and reruns of the same start---and each candidate's advantage is a Monte-Carlo estimate from real forks of the current student. Each round spends its simulation and expert budget in proportion to measured headroom per unit cost, calibrates that allocation by leave-one-out on its own data, and accepts the new student only if it is better on development starts. Everything is trained back into one network that keeps single-pass inference. Expert correction in the DAgger family~\citep{ross2011dagger,hoque2021thrifty}, fixed noise tickets~\citep{patil2026goldenticket}, sibling distillation~\citep{yang2026sted} and self-imitation~\citep{oh2018sil} each use one type of candidate with one weighting; \method{} is the first to measure, per task and per round, which types to use and how much.

The evidence spans six tasks on four benchmark families with four kinds of base policy---state-based diffusion policies on ManiSkill3~\citep{tao2024maniskill3}, image-based diffusion policies on robosuite/MimicGen~\citep{zhu2020robosuite,mandlekar2023mimicgen}, the released Diffusion Policy checkpoints on RoboMimic~\citep{mandlekar2021robomimic}, and the $\pi_{0.5}$ vision-language-action model on LIBERO-90~\citep{liu2023libero,pi2025pi05}---always from the same base policy as the baselines and with the same simulation budget.

\paragraph{Contributions.}
\begin{itemize}
\item \textbf{A measured account of where imitation policies lose success.} Four sources along the life of a policy and a protocol that measures, on the student's own states and before any training, the success each can return: simulator forks, continuations shared across alternatives, and held-out scoring that removes the inflation of in-sample selection (Section~\ref{sec:sources}). With it we find that the dominant source varies by task, that seed differences originate in initialization and concentrate on under-determined phases, that seeds hide headroom that averaging does not reach, and that chunk advantages are local to the state and the policy (Section~\ref{sec:analysis}).
\item \textbf{\method{}, one objective for all four sources.} Advantage-weighted maximum likelihood with four candidate generators, forked Monte-Carlo advantages, budget allocation by headroom per cost with online leave-one-out calibration, cross-round aggregation of expert labels, and a development-set gate; one set of hyper-parameters on every benchmark (Section~\ref{sec:method}).
\item \textbf{Gains at matched base policy and simulation budget.} Success rises from 61.6\% to 78.0\% on Transport, 49.0\% to 54.0\% on Tool Hang, 49.8\% to 58.6\% on Three Piece Assembly, 28.9\% to 40.8\% on PegInsertionSide, 84.0\% to 90.8\% on StackCube and 44.0\% to 66.5\% on 14 LIBERO-90 tasks. On the first five tasks this leads the strongest published method by $+6.0$, $+6.8$, $+7.4$, $+10.9$ and $+5.4$ points; at four times the budget on peg insertion, where published baselines stop improving, the lead is $+24.2$. On LIBERO-90 the lead over Golden Ticket is not significant at equal budget ($+1.5\ci{-0.9}{+3.9}$; 9 tasks won, 5 lost) and is $+4.1\ci{+1.7}{+6.6}$ at twice the budget (9 won, 1 tied, 4 lost); we read it as evidence of transfer across architectures, not as a clear win. Training the extra seeds makes our GPU time 2.2--2.3 times a baseline's on ManiSkill3 (Section~\ref{sec:exp-main}, Appendix~\ref{app:compute}).
\item \textbf{Expert calls where they matter.} With an expert, the loop raises peg insertion from 28.2\% to 84.4\% with 1{,}130 takeovers, $+17.8$ points over ThriftyDAgger-style selection with the same calls and $+13.6$ over full DAgger with 10{,}000 (Section~\ref{sec:exp-loop}).
\end{itemize}

\section{Where success is lost}
\label{sec:sources}

\subsection{Setting}
A generative policy $\pi_\theta$ maps an observation to an action chunk by integrating a learned denoising or flow update from an initial noise $z\sim\mathcal N(0,I)$; with a deterministic integrator the chunk is a function of $(\theta,z)$ and the observation.
The policy acts at \emph{decision points}: it emits a chunk, executes part of it, and samples again. An episode succeeds ($Y=1$) if the task is completed within the time limit.
Several networks $\theta_1,\dots,\theta_M$ trained on the same demonstrations with different seeds are available; one of them is the \emph{student} $\pi_t$ that we want to improve, and the rest are its \emph{seed siblings}.
For some tasks we also have an \emph{expert} that can take over from any state and play to the end (a scripted or privileged controller, or a data generator).

At a state $s$ of the student's own episode, a \emph{candidate} is a chunk that could be executed there. After executing it, the student continues to the end of the episode; a \emph{continuation} is everything that happens afterwards, including the noise of all later chunks. For candidate $a$ let $q(a;s)=\Pr[Y=1\mid s,a]$, with the probability taken over continuations of the current student.

\subsection{Four sources, one ladder of candidate sets}
Consider three nested candidate sets at $s$:
\begin{itemize}
\item $\mathcal C_{\mathrm N}(s)$: $K$ chunks of the student from $K$ initial noises (\emph{noise siblings});
\item $\mathcal C_{\mathrm S}(s)\supset\mathcal C_{\mathrm N}(s)$: in addition, chunks of the other seeds under the same noises (\emph{seed siblings});
\item $\mathcal C_{\mathrm E}(s)\supset\mathcal C_{\mathrm S}(s)$: in addition, an expert takeover from $s$ to the end.
\end{itemize}
Let $\bar q(s)$ be the mean of $q$ over the student's own candidates. The \emph{headroom} of rung $X$ is what an oracle choosing within $\mathcal C_X$ would add,
\begin{equation}
h_X(s)=\E\Bigl[q\bigl(\hat a_X(s);s\bigr)\Bigr]-\bar q(s),\qquad \hat a_X(s)\in\mathcal C_X(s),
\label{eq:headroom}
\end{equation}
where $\hat a_X$ is \emph{selected on one half of the continuations and scored on the other half} and the two directions are averaged. Selecting and scoring on the same continuations mistakes continuation luck for chunk quality and inflates headroom several-fold~\citep{gao2026headroom}; the held-out version is a lower bound.
The four sources are read off the ladder:
\begin{itemize}
\item \textcolor{cNoise}{\SNoise{}} is $h_{\mathrm N}$: success available among the student's own samples. It has two granularities: \emph{per step}, the rung above, and \emph{per episode}, where one noise ticket~\citep{patil2026goldenticket} is fixed for a whole episode and $K$ tickets from the same start are compared; the episode-level headroom is the held-out gain of choosing the best ticket for the task;
\item \textcolor{cSeed}{\SSeed{}} is $h_{\mathrm S}-h_{\mathrm N}$: what other training runs add at the same state;
\item \textcolor{cBias}{\SBias{}} is $h_{\mathrm E}-h_{\mathrm S}$: success that none of the tried candidates ($K$ noises of $M$ seeds) recovers but an expert takeover does, that is, success that needs external demonstration. It is concentrated at states where \emph{every} sibling fails; we report the fraction of such states and the expert's rescue rate there;
\item \textcolor{cRoll}{\SRoll{}} is the episode-level remainder that no choice reproduces: whether the same start succeeds when the whole episode is rerun with the \emph{same} sampling procedure. We measure it by rerunning each start $G$ times and taking the within-group variance of success. Rerunning with $G$ different tickets measures episode-level \SNoise{} instead, because a ticket, unlike luck, can be fixed at deployment. Unlike the three headrooms, this is a variance, not a gain: it says whether reruns differ at all, in different units, and Section~\ref{sec:alloc} states how the allocation converts it.
\end{itemize}
\paragraph{What the split identifies.} The nested sets define the \emph{marginal recoverable gain of adding one kind of intervention in a fixed order}: first the student's own noises, then other training seeds, then the expert. This is an operational diagnostic, not a unique identification of causes: in another order (for example, the expert before the seeds) the same total $h_{\mathrm E}$ would be shared out differently, because different candidates can fix the same failure. We order the rungs by increasing cost: other noises need no training, other seeds need additional training runs, and the expert needs a privileged controller or a human. Each source then states what one more kind of expense still returns once the cheaper ones are used, which is the question a budget allocation asks. For the same reason, \SBias{} means ``not recovered by any candidate we tried, recovered by the expert''; it can reflect a gap in the demonstrations, but also too few noises or seeds, limited capacity, or modes that the generators do not sample, and we do not equate it with data bias.
A variance analogue follows from the nested law of total variance: with seeds drawn first, noises within a seed, and continuations within a candidate, $\Var(Y\mid s)$ splits exactly into a between-seed term, a between-noise term, and a continuation term~\citep{depeweg2018decomposition,adlam2020understanding}; any seed--noise interaction is absorbed into the inner terms, so this split, too, depends on the nesting order. Variance says how random the outcome is; headroom says how much success a choice can return, which is what an improvement step needs.

\paragraph{The probe.}
Headroom concerns choosing the best candidate per state. A second, cheaper question is whether the \emph{candidate distribution as a whole} is better than the student. We answer it by evaluating, without any training, the policy that averages the denoising updates of all seeds at every integration step,
\begin{equation}
x_{k-1}=\Phi\Bigl(x_k,\tfrac1M\textstyle\sum_{m}\epsilon_{\theta_m}(x_k,k,o)\Bigr),
\end{equation}
and taking its paired difference to the student, $\Delta_{\mathrm{probe}}$. A positive probe means the seeds, pooled, know something the student does not; it is a policy-level advantage of the averaged policy, and when its interval excludes zero the seed generator also relabels the student's states with that policy (Section~\ref{sec:remedies}).

\subsection{Measurement protocol}
\label{sec:protocol}
\paragraph{Forking.} We save the simulator state at decision points sampled from the student's own episodes (one or a few per episode, before success). For MuJoCo-based robosuite, RoboMimic and LIBERO, restoring the state replays exactly. For ManiSkill3 with CPU physics, writing back the state dictionary is lossy because contact caches are not part of it; rebuilding the scene and replaying the action prefix from the start is bit-exact, and we use that. With GPU physics we measure the residual (on peg insertion, restoring during grasping lowers the replayed success by 6.6 points, but shifts the headroom by only 0.3 points, inside its interval).
\paragraph{Continuations.} Each candidate is continued by the current student a few times (2--4 in most cells), with the same noise streams across candidates of a state.
\paragraph{Number of points.} Headroom estimated on 300 points fluctuates by about one point between subsets, the same size as the differences we want to read; where simulation is cheap we use 1{,}000--2{,}000 points.
\paragraph{Evaluation.} All policies of a task are evaluated on the same fixed set of 1{,}000 initial conditions (100 per task on LIBERO), disjoint from every set used for selection. We report paired differences in percentage points with 90\% intervals from 10{,}000 bootstrap resamples of initial conditions. Hyper-parameters, training steps, tickets, and the sampling temperature are chosen on a separate development set, for us and for every baseline (one exception, the same-budget Transport recipes, is stated in Appendix~\ref{app:tasks}), and each final configuration is evaluated once (twice on Tool Hang, then averaged per episode). Multi-seed arms are averaged per episode before pairing.

\begin{figure*}[t]
\centering
\includegraphics[width=\textwidth]{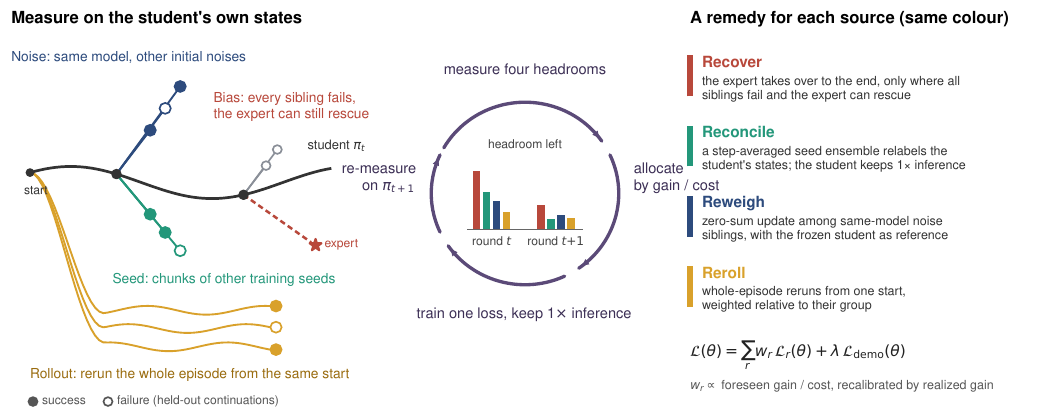}
\caption{\textbf{The \method{} loop.} Left: at states of the student's own episodes, four candidate generators---one per source---produce groups of candidates: an expert takeover where every sibling fails, chunks of other training seeds, other initial noises of the same model (per step or fixed for a whole episode), and whole-episode reruns. Each candidate is scored by real continuations of the current student. Centre: one round measures the held-out headroom of every source, splits the simulation and expert budget by calibrated gain per unit cost, trains one advantage-weighted likelihood objective together with its leave-one-out variants, and keeps the candidate that is best on development starts. Right: the generators in the colour of their source. The student is always deployed with single-pass inference.}
\label{fig:method}
\end{figure*}

\section{\method{}: one objective, four candidate generators}
\label{sec:method}

\method{} improves the student with a single objective. What differs between the four sources is only \emph{where the candidates come from}; how candidates are scored, how they are turned into a gradient, how the budget is split, and when a new student is accepted are the same for all of them, and so are the hyper-parameters on every benchmark (only budgets differ).

\subsection{One objective}
\label{sec:improve}
Let $\pi_t$ be the student after round $t$ and let $D_g$ be the state--candidate pairs bought in round $t$ by generator $g$ (Section~\ref{sec:remedies}); all states are visited by $\pi_t$ itself, as in DAgger~\citep{ross2011dagger}. \method{} maximizes an advantage-weighted likelihood on these states,
\begin{equation}
\begin{aligned}
J_t(\theta)={}&\textstyle\sum_g \alpha_g\E_{D_g}[w(\hat A)\log\pi_\theta(a|s)]\\
&+\lambda\,\E_{D_{\mathrm E}}[\log\pi_\theta(a|s)],
\end{aligned}
\label{eq:objective}
\end{equation}
where the expectations run over pairs $(s,a)$, $\hat A=\hat A(a;s)$, and $\log\pi_\theta$ is replaced by the negative denoising loss $-\ell_\theta$ for diffusion and flow policies. Three choices define it.

\paragraph{Advantage.} For a group $\mathcal G_g(s)$ of candidates at $s$, each candidate is executed for one chunk and continued by $\pi_t$ to the end of the episode $n$ times, with the same noise streams across the candidates of a state. With $\hat q(a;s)$ the continuation success rate,
\begin{equation}
\hat A(a;s)=\hat q(a;s)-\tfrac{1}{|\mathcal G_g(s)|}\textstyle\sum_{a'\in\mathcal G_g(s)}\hat q(a';s).
\label{eq:adv}
\end{equation}
Subtracting the group mean removes how good the \emph{state} is and keeps how good the \emph{candidate} is relative to its alternatives, the group-relative baseline of GRPO~\citep{shao2024grpo,ahmadian2024rloo}. The estimate is Monte-Carlo on real forks of the current student: no value function is learned (Section~\ref{sec:exp-scorer} shows why a learned one would not do). For episode-level candidates ($n=1$), $\hat A=Y-\bar Y$ within the group and every decision of the episode inherits it.

\paragraph{Weight.} $w(\hat A)=\max(\hat A,0)$, a truncated linear choice within the family of reward- and advantage-weighted regression~\citep{peters2007rwr,peng2019awr}, which regress onto candidates with a non-negative, non-decreasing function of their advantage. Within one group, a $\chi^2$ trust region around the candidate distribution $\rho$ has the solutions $\pi'(a_i)=\rho_i\bigl[1+(\hat A_i-\nu)/(2\lambda)\bigr]_+$, with $\nu$ and $\lambda$ the multipliers of normalization and of the trust region; each is proportional to $\rho_i(\hat A_i-\tau)_+$ for a threshold $\tau$ that grows with the radius (Appendix~\ref{app:chi2}). The normalized $\max(\hat A,0)$ is the member with $\tau=0$: it is exact only for one state-dependent radius, not for a fixed trust region, and because Eq.~\eqref{eq:objective} does not normalize per state it also gives more total weight to groups with a larger spread of advantages. A KL penalty gives the exponential weights of reward- and advantage-weighted regression and MPO instead~\citep{peters2007rwr,peng2019awr,abdolmaleki2018mpo}. We use the truncated linear form because it needs no temperature and degrades gracefully when $\hat A$ is estimated from two continuations.

\paragraph{Anchor.} $D_{\mathrm E}$ is the expert-label pool: the demonstrations and every successful expert takeover of earlier rounds, row-weighted equally, plus the student's own positively weighted candidates of earlier rounds with a weight that halves every round (Section~\ref{sec:loop}). $\lambda$ gives the anchor half of every batch; $\alpha_g$ splits the other half (Section~\ref{sec:alloc}).

\paragraph{A zero-sum variant of the same step.} When a group consists of the student's own samples and the candidates as a whole are not better than the student, regressing onto them pulls the student towards their mixture. The same target can instead be written relative to the frozen student, in the style of Diffusion-DPO~\citep{rafailov2023dpo,wallace2024diffusiondpo}: with $q^\star_i\propto\max(\hat A_i,0)$,
\begin{equation}
\mathcal L_{\mathrm{zs}}=-\sum_i q^\star_i\log\operatorname{softmax}_i\bigl(-\beta\,[\ell_\theta(a_i)-\ell_{\pi_t}(a_i)]\bigr).
\label{eq:zs}
\end{equation}
At $\theta=\pi_t$ the gradient of the loss is $\nabla_\theta\mathcal L_{\mathrm{zs}}=\beta\sum_i(q^\star_i-\tfrac1K)\,\nabla_\theta\ell_\theta(a_i)$, with $K$ the group size, so a gradient-descent step moves $\theta$ along $-\nabla_\theta\mathcal L_{\mathrm{zs}}=\beta\sum_i(q^\star_i-\tfrac1K)\,\nabla_\theta\bigl(-\ell_\theta(a_i)\bigr)$: it raises the likelihood surrogate $-\ell$ of candidates with $q^\star_i>\tfrac1K$ and lowers it for the others. These are the normalized weights of Eq.~\eqref{eq:objective} centred within the group, so the equal-weight self-training component vanishes to first order, with a trust region to $\pi_t$ given by the bounded log-ratio. It is not the default. It enters each round only as one of the candidates that the gate chooses from (Section~\ref{sec:loop}), because which of the two is better depends on the task: on Tool Hang, where the base is strong and the seed ensemble is worse than the student, the zero-sum step gains $+5.9$ points over the base while weighted regression on the same labels does not move it ($-0.1$ at its better learning rate); inside the loop on peg insertion (official and 1\,mm) it lowered development success in three of the four cases where we isolated it and raised it by 4.4 points in the fourth.

\subsection{Four candidate generators}
\label{sec:remedies}
Ordered along the life of a policy---data, training, sampling, execution---each source of lost success has one generator. A generator acts only on states that carry its source: groups with mixed outcomes, or states where every sibling fails and the expert succeeds.

\paragraph{\textcolor{cBias}{\Recover{}} (data, \SBias{}).} At states where all of the student's and its siblings' candidates fail in both continuation halves, the group is completed by an expert that takes over and plays \emph{to the end}. The sibling mean is zero there, so a successful takeover has $\hat A=1$ and joins the expert-label pool for all later rounds; a failed one is charged and discarded. This is the DAgger family~\citep{ross2011dagger,kelly2019hgdagger,hoque2021thrifty} with one change: the expert is only asked where the student's own siblings have already failed. Among such states, takeovers are allocated by estimated risk times rescue probability (a logistic model fitted on a random quarter of the calls; uniform when fewer than 24 rescues are available). Full takeovers matter: on 1-mm peg insertion, using expert chunks as one more candidate scored by student continuations lowered success by 9 points, while full takeovers from the same 3{,}000 states raised it by 4.1.

\paragraph{\textcolor{cSeed}{\Reconcile{}} (training, \SSeed{}).} The group holds one chunk from each training seed under a shared initial noise, plus a \emph{consensus chunk} obtained by averaging the seeds' denoising updates at every integration step. Where the consensus chunk is the best candidate, the student learns it. The probe $\Delta_{\mathrm{probe}}$ of Section~\ref{sec:sources} adds a policy-level estimate: when its interval excludes zero, the averaged policy is better than the student as a whole, and it labels the student's own states as a teacher (a DAgger round with the ensemble as labeller, with policy-level advantage $\Delta_{\mathrm{probe}}$ and no per-state continuations). One network at single-pass inference then inherits what the ensemble knows.

\paragraph{\textcolor{cNoise}{\Reweigh{}} (sampling, \SNoise{}).} The same model sampled with different initial noises, at two granularities. \emph{Per step}, $K$ noises at $s$ give $K$ chunks. \emph{Per episode}, a noise ticket $z$ is fixed for a whole episode~\citep{patil2026goldenticket}; $K$ tickets from the same start form a group, and $\hat A_k=Y_k-\bar Y$. Episode-level groups are used in two ways: for training through Eq.~\eqref{eq:objective}, and for \emph{deployment-time selection}, where a ticket is searched for the current student on development starts and fixed at test time. Selection is the $\arg\max$ limit of the same weighting; it changes the deployed policy, not the network, and its simulation budget is allocated together with the others.

\paragraph{\textcolor{cRoll}{\Reroll{}} (execution, \SRoll{}).} The same start, rerun $G$ times with the \emph{same} sampling procedure, differs only by luck. A rerun cannot be selected at deployment, and the group carries no information about which decision mattered, so the advantage is assigned to the whole episode, $\hat A_g=Y_g-\bar Y$, and the episode is used for training only. Episode-level noise groups differ from reruns in exactly this respect: what differs between tickets is reproducible.

\subsection{Allocation with leave-one-out calibration}
\label{sec:alloc}
Each round first measures the held-out headroom $h_g$ of every source on a small subset of the forks (Section~\ref{sec:sources}). The foreseen gain of generator $g$ is $\hat G_g=\kappa_g h_g$ (zero when the interval of $h_g$ includes zero). The round's simulation budget is split in proportion to $\hat G_g/c_g$, with $c_g$ the measured simulator steps per unit of data; expert calls are capped by the number of all-fail states the expert is expected to rescue; and the training shares are $\alpha_g\propto\hat G_g$.
The scale $\kappa_g$ is calibrated on the round's own data by leave-one-out: besides the full update $U$, the round trains $U\setminus g$ for every active generator (same start, data and steps; the removed share is redistributed, the anchor is unchanged), and the realized marginal contribution is $m_g=\mathrm{dev}(U)-\mathrm{dev}(U\setminus g)$. Then $\kappa_g\leftarrow\kappa_g\cdot\mathrm{clip}(m_g/\hat G_g,\tfrac14,4)$, and a generator with $m_g\le0$ receives no share in the next round. Leave-one-out measures exactly what $\hat G_g$ predicts---the effect of $g$ at its actual dose---and cancels effects common to all arms, such as drift of the anchor, that distort calibrations based on single-generator models.
\SRoll{} needs one more step. Its measurement is the within-group variance of success over $G$ reruns, $\hat p(1-\hat p)\,G/(G-1)$ averaged over starts, not a held-out gain, so it is not on the scale of the other three; $\kappa_{\mathrm{Roll}}$ converts it into a foreseen gain. Its prior (0.1, against 2 for \SSeed{} and \SNoise{} and 1.4 for \SBias{}) was taken from single-generator results before any loop, and leave-one-out updates it like the others. The share of \Reroll{} is therefore set by this calibration rather than by the measurement itself: the variance says whether reruns carry any signal (it is zero when all reruns agree), not how much training on them returns, and since $\kappa_g$ moves by at most a factor of four per round over at most three rounds, a poorly chosen prior is corrected only slowly. A commensurate measure of what reruns can return is left open.

\subsection{The loop: aggregate, gate, repeat}
\label{sec:loop}
\paragraph{Data accumulate across rounds.} Every successful takeover of rounds $0,\dots,t-1$ stays in the anchor with equal weight, since an expert label is valid whichever student visited the state; the student's own positive candidates of round $p$ are kept with weight $0.5^{\,t-p}$ times their original share (at most half of the anchor), since they come from older students; zero-sum groups of earlier rounds are dropped, because their reference is no longer the current student. Aggregation is necessary: on PegInsertionSide, continuing the round-0 student on the new round's data and the demonstrations alone lowered development success from 67.1\% to 50.5--55.3\% (demonstrations alone: 47.2\%), while adding the round-0 expert windows to the anchor raised it to 79.4\%.

\paragraph{A gate chooses among several candidate students.} A round trains the full update $U$, the leave-one-out updates $U\setminus g$ (which calibration needs anyway), the zero-sum variant when a group is anchored at the student, and a pruned update without all generators of negative marginal contribution. Each is evaluated on development starts at its selected sampling temperature, and $\pi_{t+1}$ is the best of these candidates and $\pi_t$. If $\pi_t$ is best, the round is rejected; its data still enter the aggregate and its expert calls are still charged. The returned policy is the last accepted one, so the loop never ends below its best development round, and a generator that hurts on a given task is switched off by the data of that task rather than by a per-task rule. Only the final policy is evaluated, once, on held-out starts.

\paragraph{Stopping.} The loop stops when no headroom interval excludes zero, when the budget is spent, or after three rounds. If episode-level noise headroom remains, the last step is a ticket search for the final student.

Read as reinforcement learning, measurement is Monte-Carlo policy evaluation on forks of the current policy, Eq.~\eqref{eq:objective} is an advantage-weighted policy improvement (per group, a $\chi^2$ trust-region step at a state-dependent radius) projected onto the network, and the loop is approximate policy iteration~\citep{bertsekas1996ndp}, or expert iteration~\citep{anthony2017exit} in which the ``search'' is physical branching in the simulator and the candidate set spans data, training, sampling and execution.

\begin{algorithm}[t]
\caption{\method{}}
\label{alg:loop}
\small
\begin{algorithmic}[1]
\Require base $\pi_0$, seed family, optional expert, budget per round, priors $\kappa_g$
\For{$t=0,1,2$}
\State sample states from $\pi_t$'s episodes; fork; build groups of all four generators
\State measure held-out $h_g$ and $\Delta_{\mathrm{probe}}$; \textbf{if} no $h_g>0$ \textbf{then stop}
\State $\hat G_g\gets\kappa_g h_g$; split budget by $\hat G_g/c_g$; collect data and takeovers
\State $D_{\mathrm E}\gets$ demos $\cup$ takeovers of rounds $\le t$ $\cup$ decayed own positives
\State train from $\pi_t$: $U=\arg\max J_t$, $U\setminus g$ for active $g$, zero-sum and pruned variants
\State select each candidate's temperature on development starts
\State $\pi_{t+1}\gets$ best of candidates and $\pi_t$ on development starts \Comment{gate}
\State $m_g\gets\mathrm{dev}(U)-\mathrm{dev}(U\setminus g)$; update $\kappa_g$; zero share if $m_g\le0$
\EndFor
\State if episode-level noise headroom remains, search a ticket for the final policy
\end{algorithmic}
\end{algorithm}

\paragraph{Default hyper-parameters (all benchmarks).} Five noises per state and five seeds (two or three where only those exist); two continuations per candidate, one to select and one to score in headroom; 1{,}500 states to measure headroom; 300 starts $\times$ 8 for episode-level groups; anchor half of every batch; $\kappa$ priors 2 (\SSeed{}, \SNoise{}), 0.1 (\SRoll{}), 1.4 (\SBias{}), taken from single-generator results obtained before any loop and never changed; expert calls per round: half of the remaining cap in rounds 0 and 1, all of it in round 2; zero-sum variant with $\beta=100$ and log-ratio clipped at $\pm5$; continued training with the base's official optimizer, learning rate and steps chosen once on development starts from \{official, official/10\} $\times$ \{$S$, $2S$\}; temperature from $\{1,0.5,0.25,0\}$, changed from 1 only if better by two paired standard errors; at most three rounds; two training seeds for the final model.

\paragraph{Relation to earlier configurations.} The cells of Table~\ref{tab:main} were produced before the loop was unified and are special cases of it: weighted seed and noise groups with a re-searched ticket (PegInsertionSide, StackCube; a ticket search is deployment-time selection), ensemble relabelling selected by a positive probe (Three Piece Assembly), the zero-sum variant on seed groups selected by a negative probe (Tool Hang), weighted seed groups without the demonstration anchor (Transport), and episode-level noise groups for training and selection (LIBERO-90). Section~\ref{sec:exp-loop} reports the loop with an expert, run with an earlier gate whose candidates were the full update with and without the zero-sum terms.

\section{Experiments}
\label{sec:experiments}

\subsection{Setup}
\label{sec:setup}
\paragraph{Tasks and base policies.} We use six tasks that span four benchmark families and four kinds of base policy (details in Appendix~\ref{app:tasks}):
\emph{Transport} and \emph{Tool Hang} from RoboMimic~\citep{mandlekar2021robomimic}, starting from the released low-dimensional Diffusion Policy checkpoints~\citep{chi2023diffusionpolicy} (Transport: the checkpoint trained on multi-human data; Tool Hang: proficient-human data);
\emph{Three Piece Assembly} (MimicGen D2) in robosuite~\citep{zhu2020robosuite,mandlekar2023mimicgen} with an image-based diffusion policy;
\emph{PegInsertionSide} and \emph{StackCube} in ManiSkill3~\citep{tao2024maniskill3} with the official diffusion-policy baseline trained on 100 demonstrations;
and the 14 LIBERO-90 tasks~\citep{liu2023libero} on which $\pi_{0.5}$~\citep{pi2025pi05} succeeds on 10--80\% of the 50 official initial states (selection rule in Appendix~\ref{app:tasks}).
For the expert-call study (Section~\ref{sec:exp-expert}) we add a peg-insertion variant with 3\,mm clearance and a closed-loop privileged expert, and for the diagnosis study (Section~\ref{sec:exp-foresee}) four clearances from 12\,mm to 0.5\,mm.

\paragraph{Baselines.} On every task we compare with the published methods that improve a generative policy from its own interaction without new demonstrations, run from the \emph{same} base checkpoint with the \emph{same} simulation budget: StED~\citep{yang2026sted} as published (sibling chunks at restored states, exponential advantage weights), Golden Ticket~\citep{patil2026goldenticket} (search for one initial-noise vector, with its successive-halving search), and self-imitation on successful episodes~\citep{oh2018sil}. On Tool Hang we also run the pairwise preference loss of ADAPT~\citep{tian2026adapt}. With an expert, we compare with full DAgger~\citep{ross2011dagger}, ThriftyDAgger-style selection~\citep{hoque2021thrifty} and random state selection at equal numbers of expert calls.

\paragraph{Budgets.} The \emph{same budget} gives every method as many simulator steps as \method{} uses for branching and continuations (or the same number of LIBERO episodes). The \emph{large budget} gives everyone two to four times as much. Training additional seeds is an extra cost of \method{}: on ManiSkill3, counting it, our same-budget run uses 2.2--2.3 times the GPU time of a baseline's same-budget run, yet still less than a baseline's four-times run, which it outperforms (Appendix~\ref{app:compute}).

\begin{table*}[t]
\centering\small
\caption{\textbf{Main results.} Success rate (\%) on 1{,}000 held-out initial conditions per task (LIBERO: 14 tasks $\times$ 100). All methods start from the same base policy and use the same simulation budget. ``Self-imit.'' trains on the policy's own successful episodes. $\Delta$ is the paired difference to the strongest baseline in the row, with a 90\% bootstrap interval. FourSight cells with two training seeds are averaged per episode. The last two columns give the large budget (2$\times$ or 4$\times$ for every method).}
\label{tab:main}
\setlength{\tabcolsep}{4pt}
\resizebox{\textwidth}{!}{\begin{tabular}{@{}lccccccc@{\hspace{12pt}}cc@{}}
\toprule
& \multicolumn{7}{c}{Same budget} & \multicolumn{2}{c}{Large budget} \\
\cmidrule(lr){2-8}\cmidrule(l){9-10}
Task (benchmark) & Base & StED & G.\ Ticket & Self-imit. & \method{} & Gen. & $\Delta$ vs.\ best & \method{} & $\Delta$ vs.\ best \\
\midrule
Transport (RoboMimic) & 61.6 & 72.0 & 60.7 & 62.8 & \textbf{78.0} & S$^{c}$ & $+6.0\ci{+3.6}{+8.5}$ & \multicolumn{2}{c}{later version} \\
Tool Hang (RoboMimic) & 49.0 & 47.1 & 46.8 & 47.2 & \textbf{54.0} & S$^{s}$ & $+6.8\ci{+4.3}{+9.3}$ & \multicolumn{2}{c}{later version} \\
Three Piece Asm. (robosuite) & 49.8 & 48.4 & 49.2 & 51.2 & \textbf{58.6} & S$^{e}$ & $+7.4\ci{+5.1}{+9.6}$ & 58.3 (2$\times$) & $+8.0\ci{+5.6}{+10.4}$ \\
PegInsertionSide (ManiSkill3) & 28.9 & 29.9 & 29.5 & 27.5 & \textbf{40.8} & S$^{c}$\,N\,T & $+10.9\ci{+8.1}{+13.6}$ & 51.7 (4$\times$) & $+24.2\ci{+21.1}{+27.3}$ \\
StackCube (ManiSkill3) & 84.0 & 85.3 & 85.4 & 84.2 & \textbf{90.8} & S$^{c}$\,T & $+5.4\ci{+3.8}{+7.1}$ & 91.9 (4$\times$) & $+6.2$ \\
LIBERO-90, 14 tasks ($\pi_{0.5}$) & 44.0 & -- & 65.0 & 62.8 & \textbf{66.5} & N$^{\mathrm{ep}}$ & $+1.5\ci{-0.9}{+3.9}$ & 73.5 (2$\times$) & $+4.1\ci{+1.7}{+6.6}$ \\
\bottomrule
\end{tabular}}
\vspace{2pt}
{\footnotesize Generators used in each cell (all are special cases of Algorithm~\ref{alg:loop}, run before the loop was unified; Section~\ref{sec:loop}): S = seed groups with the weights of Eq.~\eqref{eq:objective} ($^{c}$; on Transport without the demonstration anchor), with the zero-sum variant ($^{s}$), or ensemble relabelling selected by a positive probe ($^{e}$); N = per-step noise groups, weighted; T = deployment-time ticket search on the trained model (episode-level \Reweigh{}); N$^{\mathrm{ep}}$ = episode-level noise groups (8 tickets per start) used for training, plus T at the large budget. On Tool Hang, ADAPT's pairwise preference loss on the same siblings reaches 43.8. On PegInsertionSide the base is the seed with the best development score among five; all baselines start from that seed too. On LIBERO, if both methods search their ticket on the same starts, the large-budget difference is $+4.0\ci{+1.8}{+6.2}$; per-task results are in Appendix~\ref{app:libero}.}
\end{table*}

\subsection{Main results}
\label{sec:exp-main}
Table~\ref{tab:main} compares \method{} with the strongest published method on each task. At the same budget \method{} leads on five of the six tasks by $+5.4$ to $+10.9$ points, with intervals that exclude zero; on LIBERO-90 the difference to Golden Ticket is not significant ($+1.5\ci{-0.9}{+3.9}$).

Three things are worth noting. First, \emph{the published baselines often do not move the base policy}. On Tool Hang all four are below the base (StED $-1.9$, Golden Ticket $-2.2$, self-imitation $-1.8$, ADAPT $-5.2$ points), on Three Piece Assembly they are within $[-1.4,+1.5]$ of it, and on PegInsertionSide within $[-1.4,+1.0]$. Tool Hang is the case the probe was built for: the base is strong and trained on proficient demonstrations, the step-averaged ensemble is \emph{not} better than the student, and learning towards the policy's own samples makes it worse. With the student as anchor, the zero-sum update gains $+5.0\ci{+2.4}{+7.6}$ over the base, while training on the same seed siblings with ADAPT's pairwise loss falls 11.0 points below the base.
Second, \emph{the lead grows with budget where baselines saturate}. On PegInsertionSide, StED with four times the budget scores 27.5\%, lower than with one (29.9\%), and Golden Ticket and self-imitation gain at most 3.9 points; \method{} re-measures after its first round, finds seed headroom still above threshold, spends the extra budget on a second round of seed siblings, and reaches 51.7\%, a lead of $+24.2$ points. On StackCube the lead stays about the same ($+5.4\to+6.2$), as expected when the base is already at 84\%.
Third, \emph{on Three Piece Assembly one student at single-pass inference matches the five-seed ensemble that teaches it} (58.6\% versus 58.4\% for the ensemble at five times the inference cost; difference $+0.2\ci{-2.2}{+2.5}$). A second round at twice the budget does not add more (58.3\%), because the teacher is the ceiling of \Reconcile{}; a ten-seed teacher is being evaluated.

On LIBERO-90 the source of lost success is mostly episode-level: choosing one noise ticket per task raises $\pi_{0.5}$ from 44.0\% to 65.0\%. Training on these episode-level noise groups per task reaches 66.5\%, not significantly above Golden Ticket at the same budget (9 tasks won, 5 lost; Appendix~\ref{app:libero}), and at twice the budget re-searching a ticket on the trained model gives 73.5\% against 69.4\% for Golden Ticket with twice as many tickets ($+4.1\ci{+1.7}{+6.6}$; 9 won, 1 tied, 4 lost). Much of this mean comes from one task: without task 77 ($+37$ points) the large-budget difference falls from $+4.1$ to $+1.6$. We therefore read LIBERO-90 as evidence that the method transfers to a vision-language-action model, not as a clear improvement over Golden Ticket. Training one model on all 14 tasks instead of one per task lost 5.4 points to Golden Ticket, so the per-task setting is the one we report.

\begin{table}[t]
\centering\small
\caption{\textbf{Each generator pays where its source has headroom.} Single generators, each paired against its own base on 1{,}000 held-out starts (LIBERO: $14\times100$). $h$: held-out headroom of the matching rung (points); ``--'' where it was not measured with the unified protocol. The anchor of the update is given in parentheses (cand.: candidates).}
\label{tab:remedies}
\footnotesize
\setlength{\tabcolsep}{1.8pt}
\begin{tabular}{@{}llcr@{}}
\toprule
Source & Task (anchor) & $h$ & Gain over base \\
\midrule
\textcolor{cNoise}{\SNoise{}} & Peg 3\,mm, 1k demos (cand.) & 2.73 & $+16.7$ \\
 & Peg 12\,mm, 1k demos (cand.) & 0.17 & $-8.3$ \\
\quad episode & LIBERO-90, 14 tasks & -- & $+22.5\ci{+20.0}{+25.0}$ \\
 & Threading (robosuite) & -- & $+2.9\ci{+0.6}{+5.1}$ \\
\midrule
\textcolor{cSeed}{\SSeed{}} & Transport (cand.) & 3.43 & $+16.6$ \\
 & StackPyramid (cand.) & 4.08 & $+15.6$ \\
 & StackCube, own base (cand.) & 2.66 & $+12.9$ \\
 & Tool Hang (student, zero-sum) & 2.99 & $+5.0\ci{+2.4}{+7.6}$ \\
 & Three Piece Asm.\ (\Reconcile{}) & -- & $+8.8\ci{+6.2}{+11.4}$ \\
\midrule
\textcolor{cBias}{\SBias{}} & PegInsertionSide, 255 calls & -- & $+23.4$ \\
\quad\Recover{} & StackCube, 255 calls & -- & $+10.0$ \\
 & Peg 1\,mm, 3{,}000 calls & 6.30 & $+4.7\ci{+2.3}{+7.1}$ \\
\bottomrule
\end{tabular}
\end{table}

\subsection{Each generator pays where its source has headroom}
\label{sec:exp-remedies}
Table~\ref{tab:remedies} collects single-generator results. Where the matching rung has large held-out headroom, training on that generator gains 10--17 points; where it has none, it gains nothing or hurts. The cleanest contrast is a single change of one factor: widening the peg-hole clearance from 3\,mm to 12\,mm drops the noise headroom from 2.73 to 0.17, and the noise-sibling gain falls from $+16.7$ to $-8.3$. Episode-level noise groups illustrate the same point: on LIBERO, where tickets alone move success by tens of points, training on them gains $+22.5$; on robosuite Threading, where episode-level differences are small, it gains $+2.9$, only $0.8$ more than training on successes. \SRoll{} proper (reruns with the same sampling) has no held-out single-generator cell yet; in the round-0 leave-one-out on PegInsertionSide its marginal contribution is $+2.0\ci{-0.6}{+4.5}$ points on development starts.

To separate what comes from \emph{choosing} chunks from what comes from merely training on one's own states, we trained the same labels with equal weights. The difference between weighted and equal-weight training---the value of choosing---has a rank correlation of $+0.91$ with the held-out headroom across 11 cells, while the equal-weight term itself is predicted in sign by the probe in all five cells where it exceeds one point. This is why the method keeps two numbers per rung: headroom for \emph{how much} choosing can give, the probe for \emph{which anchor} to train towards.

\subsection{The full loop at equal expert calls}
\label{sec:exp-loop}
\begin{table}[t]
\centering\small
\caption{\textbf{The \method{} loop against expert-query baselines at equal numbers of expert calls.} Success (\%) on 1{,}000 held-out starts at each method's selected temperature, two training seeds averaged per start; $\Delta$: loop minus method, paired, 90\% bootstrap interval. All methods start from the same base and use the same expert. ``Bias-only loop'' runs the same loop with the expert generator alone; ``Bias only (round 0)'' is the round-0 update with expert takeovers alone (one seed). On StackCube the rounds were retrained with cross-round aggregation and the gate on the data of the first run.}
\label{tab:loop}
\footnotesize
\setlength{\tabcolsep}{2.6pt}
\begin{tabular}{@{}lrcr@{}}
\toprule
Method & Calls & Success & $\Delta$ (loop $-$ it) \\
\midrule
\multicolumn{4}{@{}l}{\emph{PegInsertionSide}} \\
\method{} loop ($\tau{=}1$: 81.5) & 1{,}130 & \textbf{84.4} & -- \\
Bias-only loop (ablation) & 1{,}120 & 88.9 & $-4.4\ci{-6.2}{-2.8}$ \\
Risk $\times$ rescue only & 1{,}130 & 80.0 & $+4.4\ci{+2.5}{+6.4}$ \\
Random states & 1{,}130 & 72.6 & $+11.8\ci{+9.8}{+14.0}$ \\
Bias only (round 0) & 1{,}024 & 71.3 & $+13.1\ci{+10.8}{+15.4}$ \\
Full DAgger & 10{,}000 & 70.9 & $+13.6\ci{+11.4}{+15.8}$ \\
ThriftyDAgger-style & 1{,}130 & 66.7 & $+17.8\ci{+15.5}{+20.0}$ \\
Base & 0 & 28.2 & $+56.2\ci{+53.6}{+58.8}$ \\
\midrule
\multicolumn{4}{@{}l}{\emph{StackCube}} \\
\method{} loop & 435 & 96.1 & -- \\
ThriftyDAgger-style & 435 & 96.4 & $-0.3\ci{-1.2}{+0.5}$ \\
Risk $\times$ rescue only & 435 & 96.1 & $0.0\ci{-0.8}{+1.0}$ \\
Random states & 435 & 95.9 & $+0.2\ci{-0.6}{+1.0}$ \\
Full DAgger & 10{,}000 & 95.9 & $+0.2\ci{-0.7}{+1.1}$ \\
Bias only (round 0) & 362 & 95.4 & $+0.7\ci{-0.2}{+1.6}$ \\
Base & 0 & 84.4 & $+11.7\ci{+9.8}{+13.6}$ \\
\bottomrule
\end{tabular}
\end{table}
Table~\ref{tab:loop} runs Algorithm~\ref{alg:loop} for up to three rounds from the official base policy with a total cap of 2{,}048 expert calls, and compares it with expert-query methods at the number of calls the loop actually used. On PegInsertionSide the loop spends 1{,}130 calls and raises success from 28.2\% to 84.4\% (68.7\% after round 0, 80.2\% after round 1); ThriftyDAgger-style selection with the same calls reaches 66.7\%, random selection 72.6\%, and full DAgger with 10{,}000 calls 70.9\%. At $\tau=1$ for every method the loop still leads ThriftyDAgger-style selection by $+15.3\ci{+13.0}{+17.6}$ and full DAgger by $+10.6\ci{+8.5}{+12.8}$. The measured headrooms explain how the calls are spent: in round 0 the Bias headroom is 25.0 points and the other three sum to about 15, so 82\% of the predicted gain goes to expert takeovers (1{,}024 calls); after one round the Bias headroom falls to 3.8 and then 2.2 points, and the loop spends only 58 and 48 calls in the next two rounds. On StackCube the base is already at 84.4\% and every expert-query method reaches about 96\%, so the loop ties.

\paragraph{When the measurement says ``spend it on Bias''.} The ablation in Table~\ref{tab:loop} runs the same loop---same start, call cap, aggregation and gate---with the expert generator alone, and spends the simulation budget of each round on forking more states to enlarge the pool of all-fail states. It reaches 88.9\% with 1{,}120 calls, $4.4\ci{2.8}{6.2}$ points above the full loop. The measurement already points this way: on this task expert-recoverable error carries 82\% of the foreseen gain in round 0, while the seed and noise generators add data whose headroom is only 0.6--2.6 points. At that dose their contribution is negative. In the round-0 leave-one-out, removing the per-step zero-sum term gains $2.8\ci{+0.3}{+5.2}$ points on development starts, removing the seed group $0.9$ ($4.5$ when the expert share is held at one half), and removing reruns loses $2.0$; replacing the zero-sum term with weighted regression leaves the held-out score unchanged ($69.6\%$ versus $68.7\%$). On StackCube removing any one of the three helps by $0.6$--$0.9$ points, and the round-0 update with expert takeovers alone is $2.0$ points better on development starts than the full one; on 1\,mm peg insertion the opposite holds (28.2\% versus 24.9\% at $\tau=1$). On a task dominated by expert-recoverable error, allocation by measured headroom should therefore concentrate the budget on \SBias{}. This is what the leave-one-out calibration and the gate of Section~\ref{sec:loop} do: a generator whose leave-one-out contribution is negative loses its share, and the update without it is among the gate's candidates. The loop of Table~\ref{tab:loop} used an earlier gate whose candidates were the full update with and without the zero-sum terms, which cannot switch a generator off.

\subsection{Calling the expert only where siblings fail}
\label{sec:exp-expert}
\begin{figure*}[t]
\centering
\includegraphics[width=\textwidth]{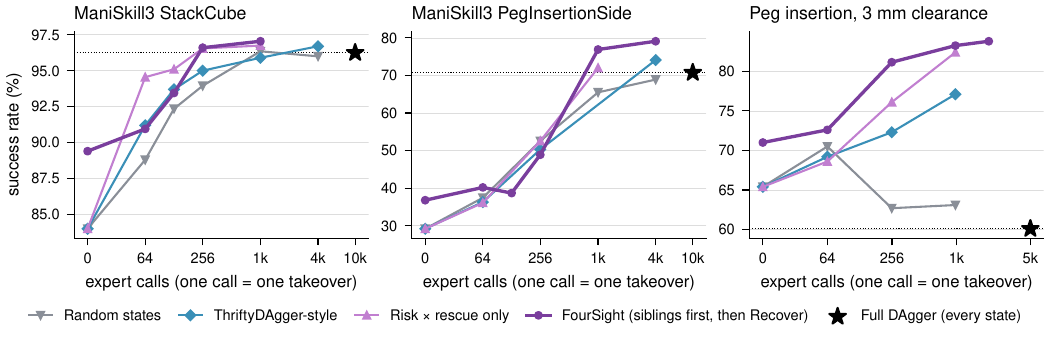}
\caption{\textbf{Expert calls versus success.} Every method uses the same expert, which takes over from a selected student state and plays to the end; one call is one takeover. \method{} first applies the sibling generators (its curves start above the base at zero calls) and asks the expert only at states where all siblings fail, ranked by risk $\times$ estimated rescue rate. ``Risk $\times$ rescue only'' uses the same ranking without sibling routing. The star is full DAgger with an expert label at every visited state. 1{,}000 held-out starts, $\tau=1$; two training seeds for most cells.}
\label{fig:frontier}
\end{figure*}
When an expert is available, \SBias{} can be removed directly, but expert calls are the expensive part. Figure~\ref{fig:frontier} compares how fast success rises with the number of expert takeovers.
On PegInsertionSide, \method{} reaches 76.9\% with 1{,}024 calls, above full DAgger with 10{,}000 calls (70.9\%), and 79.1\% with 4{,}096 calls against 74.1\% for ThriftyDAgger-style selection ($+5.0\ci{+2.8}{+7.3}$). Reaching 90\% of full DAgger's gain takes 614 calls, against 696 for the same ranking without sibling routing, about 1{,}600 for random states and 1{,}700 for ThriftyDAgger-style selection. On the 3\,mm variant, full DAgger with 5{,}000 calls ends \emph{below} the base (60.1\% versus 65.4\%), whereas 1{,}000 targeted calls reach 83.3\% ($+6.2\ci{+4.1}{+8.2}$ over ThriftyDAgger-style selection at the same count).
The advantage is not uniform. At 255 calls on PegInsertionSide, \method{} is 3.6 points below random selection, and on StackCube the ranking alone reaches the 90\% mark with fewer calls (116) than \method{} (181), because sibling routing leaves a pool in which the expert's rescue rate is only 46\%, and the rescue model fitted on a handful of takeovers ranks it poorly. We report these as they are; which states to send to the expert is the least settled part of the method (Section~\ref{sec:limitations}).

\section{Analysis}
\label{sec:analysis}

\subsection{Where seed differences come from}
\label{sec:exp-seed}
\begin{figure*}[t]
\centering
\includegraphics[width=\textwidth]{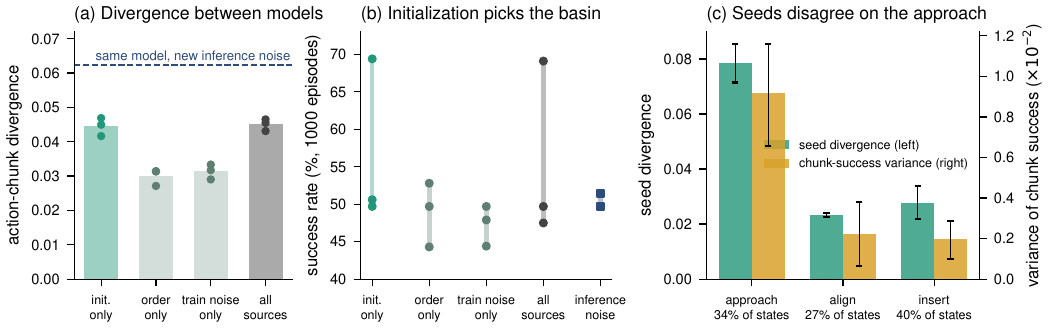}
\caption{\textbf{Seed differences come from initialization and sit on the approach.} Peg insertion (3\,mm recipe, 1{,}000 demonstrations, 100k training steps). Each group holds three models that differ only in the named source of training randomness; ``all sources'' changes all three. (a) Mean action-chunk divergence between models on 5{,}000 student states; dots are model pairs. (b) Development success of each model (1{,}000 episodes, same inference noise); squares: one model with two inference-noise streams. (c) For five independently trained seeds, divergence and the variance of continuation success across seed chunks, by task phase (intervals resample states).}
\label{fig:seed}
\end{figure*}
\SSeed{} headroom is large on several tasks, which raises the question of what makes two training runs differ. On peg insertion we rewrote training so that its three sources of randomness---network initialization, data order, and the diffusion noise and timestep drawn during training---come from three independent generators, and trained models that differ in exactly one of them (re-running a fixed triple reproduces the weights bit for bit).
Figure~\ref{fig:seed} shows the result.
\emph{Initialization alone produces the full difference between seeds}: its action divergence is 0.99 times that of changing all three sources, and the spread of success rates is as large (standard deviation 11.1 versus 11.9 points). Changing only the data order or only the training noise gives about two thirds of the divergence and moves success within $\pm5$ points.
At the level of outcomes, initialization picks a basin: both models initialized with seed 3 reach 69\%, while all seven models initialized with seeds 1 or 2 lie between 44\% and 53\%, whatever their data order or training noise.
Which individual starts succeed is, by contrast, mostly inference luck: re-running one model with a new inference-noise stream changes the outcome of 43\% of episodes, as many as changing the seed does.

Seed divergence is concentrated where the demonstrations leave the choice open. Across 5{,}000 student states its rank correlation with the distance to the nearest demonstration state is 0.65, and with the multi-modality of the nearby demonstration actions 0.26 after controlling for distance; 70\% of the 10\% most divergent states lie in the approach phase, which holds 34\% of all states. In the alignment and insertion phases the seeds nearly agree, and so do their outcomes (Figure~\ref{fig:seed}c).
This is consistent with what is known about deep ensembles, whose members land in different solutions~\citep{fort2019deep}, and with under-specification~\citep{damour2020underspecification}; what the measurement adds for imitation is where the difference sits---in the under-determined approach, not the contact-rich insertion---and therefore where \Reconcile{} has something to transfer.

\subsection{Why advantages must be measured online}
\label{sec:exp-scorer}
\begin{figure*}[t]
\centering
\includegraphics[width=\textwidth]{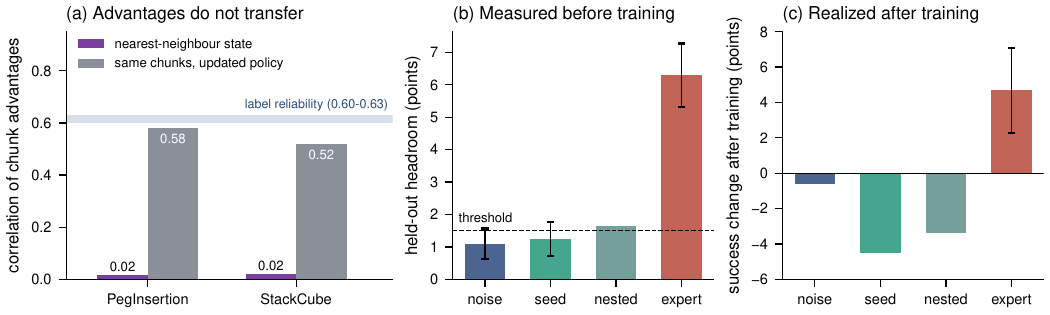}
\caption{\textbf{(a) Chunk advantages do not transfer.} Correlation between the advantage vector of a held-out state and that of its nearest training state, and between the same chunks' advantages under the base policy and under the improved policy, against the split-half reliability of the labels themselves (official ManiSkill3 base, seed candidates, 16 held-out continuations per chunk). \textbf{(b, c) The ladder foresees which rung will not pay} (peg insertion, 1\,mm clearance; 1{,}000 states). (b) Held-out headroom per rung, measured before any training; dashed line: the threshold used to decide whether a rung is worth training. (c) Success change after training on each rung with the same 3{,}000 labelled states (two training seeds each; candidate rungs paired against a re-evaluation of the student at 21.3\%, the expert rung against the student at 20.5\%; interval shown where available).}
\label{fig:scorer}
\end{figure*}
A natural way to make branching cheaper is to fit a consequence model $\hat q(s,a)$ on the forks and use it to label new states or to select chunks at deployment. On the official ManiSkill3 bases, such a model, trained on 10{,}000 forked states, ranks the chunks of a new state no better than chance (AUC 0.46--0.56). Four explanations can be ruled out with existing data: the true differences between chunks are not buried in label noise (two continuations already rank the remaining fourteen with AUC 0.78--0.79); a group-relative ranking loss or four times cleaner labels do not help; and adding the full privileged simulator state as input does not help either.
What remains is that the signal does not generalize (Figure~\ref{fig:scorer}a): the advantage vector of a held-out state correlates 0.02 with that of its nearest training state, whereas the labels themselves have a split-half reliability of 0.60--0.63; the correlation length of ``which chunk is better'' is shorter than the spacing of 10{,}000 samples. Moreover the advantage is an advantage \emph{of the current policy}: re-scoring the same chunks with continuations of the improved policy leaves a correlation of only 0.52--0.58, and a model trained under the old policy drops from AUC 0.566 to 0.504 against the new labels.
The model is still useful within one round. Used at deployment to pick among five chunks, it raises success by $+7.2$ (peg) and $+5.6$ (stack) points, gains that are invisible to single-state AUC because they accumulate over about thirty decisions; and labelling new states with it at the same cost as forking gives a better student than forking alone (37.2\% versus 35.4\% on peg). But it cannot replace forking at larger budgets: at four times the budget, the forked second round reaches 46.4\% and the model-labelled one 37.0\%.
This is why \method{} re-measures on the new student in every round, and why a learned value function trained once across policies~\citep{nakamoto2024vgps} is not a substitute in contact-rich tasks.

\subsection{The ladder foresees which rung will not pay}
\label{sec:exp-foresee}
\begin{table}[t]
\centering\small
\caption{\textbf{Diagnosis across clearances} (peg insertion, closed-loop expert, five seeds per clearance; 300 states per row). Headroom in points; ``all fail'': fraction of states where all student candidates fail; ``rescue'': expert takeover success from those states.}
\label{tab:clearance}
\setlength{\tabcolsep}{3.2pt}
\begin{tabular}{@{}lccccccc@{}}
\toprule
Clearance & Student & $h_{\mathrm N}$ & $h_{\mathrm S}$ & nested & $h_{\mathrm E}$ & all fail & rescue \\
\midrule
12 mm & 96.1 & 0.20 & 0.17 & 0.28 & 1.68 & 1.7\% & 75\% \\
3 mm & 65.9 & 0.98 & 0.78 & 1.43 & 7.48 & 20.3\% & 68\% \\
1 mm & 20.5 & 2.31 & 1.89 & 2.77 & 6.47 & 56.0\% & 43\% \\
0.5 mm & 7.4 & 0.59 & 0.82 & 1.10 & 2.40 & 61.7\% & 12\% \\
\bottomrule
\end{tabular}
\end{table}
The point of measuring first is to know, before paying for training, which generators will not help. Table~\ref{tab:clearance} shows how the ladder changes as a single factor, the clearance of the peg hole, is tightened. The expert rung dominates at every clearance; the noise and seed rungs rise from 12\,mm to 1\,mm and fall again at 0.5\,mm, where even the expert rescues only 12\% of failing states.
At 1\,mm, the first 300 states put the noise and seed rungs just above the threshold; extending to 1{,}000 states, as our point-count rule requires, brings them to $1.09\ci{0.62}{1.57}$ and $1.25\ci{0.73}{1.77}$, below the threshold, with the expert rung at $6.30\ci{5.32}{7.27}$.
The prediction, then, is that training on the student's own candidates will not help and that \Recover{} will. Figure~\ref{fig:scorer}b--c shows the outcome on the same 3{,}000 labelled states: training on noise, seed, or nested candidates leaves success at or below the student (20.7, 16.8, 17.9\% versus 21.3\%), while full expert takeovers raise it by $+4.7\ci{+2.3}{+7.1}$.
The same reading explains the other end of the scale: at 3\,mm, where the probe is large (the five-seed ensemble beats the student by $+10.5\ci{+7.7}{+13.2}$), the cheapest gains are expected from \Reconcile{}, not from the expert.

A side observation concerns temperature. Students trained with \Recover{} benefit from sampling closer to the mode ($\tau=0$ or $0.5$), by 7 to 11 points at 1\,mm, whereas the original student does not; the takeover data move the mode to the right place but widen the distribution. Wherever a temperature is selected, it is selected on the development set with the same rule for every method.

\section{Related work}
\label{sec:related}

\paragraph{Concurrent work: sibling chunks at restored states.}
StED~\citep{yang2026sted} and ADAPT~\citep{tian2026adapt}, which appeared while this work was in progress, also train vision-language-action policies from sibling action chunks at restored simulator states, continued to the end of the episode. We regard both as concurrent and independent. StED grows a Monte-Carlo tree with a learned value prior, imitates only candidates with at least one success using exponential weights, and adds a whole-episode imitation term; ADAPT branches off demonstrations, selects states where a probe shows disagreement, and trains with a pairwise preference loss. \method{} differs in three respects. It \emph{measures before it chooses}: the held-out headroom of each source decides which generator is worth running, including generators that use no siblings at all (\Recover{}, \Reroll{}), and it adds the training seed as a source of candidates. The four sources are \emph{one objective with four candidate generators}, and a development-set gate over leave-one-out and zero-sum variants decides, per task and round, which generators and which form of the update are used; the probe adds a policy-level advantage that turns the seed ensemble into a teacher when it beats the student. WISE~\citep{wise2026} also compares candidates at the same interaction point and updates the action head with group-relative advantages, but scores them inside a learned world model over a finite horizon; \method{} scores by physical continuation to the end of the episode, which a learned scorer does not replace at decision points (Section~\ref{sec:exp-scorer}). Among interactive imitation methods~\citep{ross2011dagger,kelly2019hgdagger,hoque2021thrifty}, \method{} asks the expert only where the student's own siblings all fail. And it is designed \emph{not to damage strong bases}: on Tool Hang, where StED as published and ADAPT's loss fall below the base, \method{} gains five points. We compare with both under matched budgets (Table~\ref{tab:main}).

\paragraph{Selecting among a policy's samples.} Best-of-$N$ sampling with a verifier or value function~\citep{kwok2025robomonkey,nakamoto2024vgps} and selectable-headroom measurements~\citep{gao2026headroom} show that a policy's own samples contain better actions; Golden Ticket~\citep{patil2026goldenticket} fixes one initial noise for whole episodes. We use held-out selection as a measurement and as a training signal, and our analysis of consequence models (Section~\ref{sec:exp-scorer}) explains why selection learned once across policies transfers poorly in contact-rich tasks.

\paragraph{Interactive imitation.} DAgger~\citep{ross2011dagger} and its variants that decide when to query the expert, such as ThriftyDAgger~\citep{hoque2021thrifty} and ensemble-based gating~\citep{menda2019ensembledagger}, correct the distribution shift of behaviour cloning. \Recover{} is a member of this family; what \method{} adds is the order of operations---remove what the policy's own siblings can fix first, then query the expert only where every sibling fails---which, in our experiments, needs about a tenth of full DAgger's calls.

\paragraph{Policy improvement for generative policies.} Reinforcement-learning fine-tuning of diffusion and flow policies~\citep{ren2024dppo,zhang2025reinflow,wagenmaker2025dsrl}, reward- and advantage-weighted regression~\citep{peters2007rwr,peng2019awr,abdolmaleki2018mpo}, preference optimization~\citep{rafailov2023dpo,wallace2024diffusiondpo}, and group baselines from language-model training~\citep{shao2024grpo,ahmadian2024rloo,kazemnejad2024vineppo} all provide parts of our improvement step. The vine procedure of TRPO~\citep{schulman2015trpo} already compared actions from the same state with common random numbers. Our loop is closest in spirit to expert iteration~\citep{anthony2017exit} and approximate policy iteration~\citep{bertsekas1996ndp}, with physical branching as the search.

\paragraph{Variance across seeds.} The sensitivity of deep networks and deep RL to random seeds is well documented~\citep{henderson2018matters,agarwal2021precipice}; ensembles land in different modes~\citep{fort2019deep}, and models with equal training loss can differ widely off-distribution~\citep{damour2020underspecification}; in image classification any single source of randomness suffices to produce most of the variation~\citep{summers2021nondeterminism}. In diffusion-policy imitation we find a sharper picture: initialization alone sets the basin, and the disagreement sits in the under-determined approach phase.

\section{Limitations and what comes next}
\label{sec:limitations}

\paragraph{Simulation.} Every measurement forks a simulator. The generators themselves produce ordinary training data and the deployed student uses single-pass inference, but obtaining the labels on a real robot would need resettable scenes or a learned simulator, and Section~\ref{sec:exp-scorer} shows that learned consequence models are not yet accurate enough in contact-rich phases.

\paragraph{What the foresight does and does not predict.} The ladder reliably says \emph{whether} a rung is worth training (near-zero headroom has never produced a gain from that rung in our cells) and ranks rungs within a task. It does not give a quantitative gain that transfers across benchmarks: the cross-benchmark rank correlation between noise headroom and gain is driven by peg insertion and vanishes without it, and of 35 predictions we registered before running the corresponding experiments, 9 were right, 9 partly right and 17 wrong. Choosing the expert states is the least settled part: on 1\,mm peg insertion, our risk $\times$ rescue ranking underperforms ThriftyDAgger-style selection, which picks the riskiest novel states even when they are harder to rescue.

\paragraph{Compute.} \method{} trains several seeds per task. We count this cost (Appendix~\ref{app:compute}); at the same simulation budget our total GPU time on ManiSkill3 is 2.2--2.3 times that of a baseline, so ``same budget'' in this paper means the same simulation budget, not the same compute; there, \method{} still outperforms the baselines' four-times-budget runs, which cost more GPU time.

\paragraph{Later versions.} A revised version will report the loop with the unified gate of Section~\ref{sec:loop} on all tasks, including a larger expert budget; large-budget cells on Transport and Tool Hang; the remaining tasks of each benchmark under one task-selection rule (all of RoboMimic, a full MimicGen difficulty level, and 17 LIBERO-90 tasks); second training seeds on LIBERO-90; and a ten-seed teacher for the seed generator. We are also exploring whether a world model trained on the forked data can stand in for part of the simulator.

{\small
\bibliographystyle{plainnat}
\bibliography{refs}

\begin{thebibliography}{41}
\providecommand{\natexlab}[1]{#1}
\providecommand{\url}[1]{\texttt{#1}}
\expandafter\ifx\csname urlstyle\endcsname\relax
  \providecommand{\doi}[1]{doi: #1}\else
  \providecommand{\doi}{doi: \begingroup \urlstyle{rm}\Url}\fi

\bibitem[Abdolmaleki et~al.(2018)Abdolmaleki, Springenberg, Tassa, Munos,
  Heess, and Riedmiller]{abdolmaleki2018mpo}
Abbas Abdolmaleki, Jost~Tobias Springenberg, Yuval Tassa, Remi Munos, Nicolas
  Heess, and Martin Riedmiller.
\newblock Maximum a posteriori policy optimisation.
\newblock In \emph{International Conference on Learning Representations}, 2018.

\bibitem[Adlam and Pennington(2020)]{adlam2020understanding}
Ben Adlam and Jeffrey Pennington.
\newblock {Understanding Double Descent Requires a Fine-Grained Bias-Variance
  Decomposition}.
\newblock \emph{arXiv preprint arXiv:2011.03321}, 2020.

\bibitem[Agarwal et~al.(2021)Agarwal, Schwarzer, Castro, Courville, and
  Bellemare]{agarwal2021precipice}
Rishabh Agarwal, Max Schwarzer, Pablo~Samuel Castro, Aaron Courville, and
  Marc~G. Bellemare.
\newblock {Deep Reinforcement Learning at the Edge of the Statistical
  Precipice}.
\newblock \emph{arXiv preprint arXiv:2108.13264}, 2021.

\bibitem[Ahmadian et~al.(2024)Ahmadian, Cremer, Gall{\'e}, Fadaee, Kreutzer,
  Pietquin, et~al.]{ahmadian2024rloo}
Arash Ahmadian, Chris Cremer, Matthias Gall{\'e}, Marzieh Fadaee, Julia
  Kreutzer, Olivier Pietquin, et~al.
\newblock {Back to Basics: Revisiting REINFORCE Style Optimization for Learning
  from Human Feedback in LLMs}.
\newblock \emph{arXiv preprint arXiv:2402.14740}, 2024.

\bibitem[Anthony et~al.(2017)Anthony, Tian, and Barber]{anthony2017exit}
Thomas Anthony, Zheng Tian, and David Barber.
\newblock Thinking fast and slow with deep learning and tree search.
\newblock In \emph{Advances in Neural Information Processing Systems}, 2017.

\bibitem[Bertsekas and Tsitsiklis(1996)]{bertsekas1996ndp}
Dimitri~P. Bertsekas and John~N. Tsitsiklis.
\newblock \emph{Neuro-Dynamic Programming}.
\newblock Athena Scientific, 1996.

\bibitem[Black et~al.(2024)Black, Brown, Driess, Esmail, Equi, Finn,
  et~al.]{black2024pi0}
Kevin Black, Noah Brown, Danny Driess, Adnan Esmail, Michael Equi, Chelsea
  Finn, et~al.
\newblock {$pi_0$: A Vision-Language-Action Flow Model for General Robot
  Control}.
\newblock \emph{arXiv preprint arXiv:2410.24164}, 2024.

\bibitem[Chi et~al.(2023)Chi, Xu, Feng, Cousineau, Du, Burchfiel,
  et~al.]{chi2023diffusionpolicy}
Cheng Chi, Zhenjia Xu, Siyuan Feng, Eric Cousineau, Yilun Du, Benjamin
  Burchfiel, et~al.
\newblock {Diffusion Policy: Visuomotor Policy Learning via Action Diffusion}.
\newblock \emph{arXiv preprint arXiv:2303.04137}, 2023.

\bibitem[D'Amour et~al.(2020)D'Amour, Heller, Moldovan,
  et~al.]{damour2020underspecification}
Alexander D'Amour, Katherine Heller, Dan Moldovan, et~al.
\newblock Underspecification presents challenges for credibility in modern
  machine learning.
\newblock \emph{arXiv preprint arXiv:2011.03395}, 2020.

\bibitem[Depeweg et~al.(2017)Depeweg, Hern{\'a}ndez-Lobato, Doshi-Velez, and
  Udluft]{depeweg2018decomposition}
Stefan Depeweg, Jos{\'e}~Miguel Hern{\'a}ndez-Lobato, Finale Doshi-Velez, and
  Steffen Udluft.
\newblock {Decomposition of Uncertainty in Bayesian Deep Learning for Efficient
  and Risk-sensitive Learning}.
\newblock \emph{arXiv preprint arXiv:1710.07283}, 2017.

\bibitem[Fort et~al.(2019)Fort, Hu, and Lakshminarayanan]{fort2019deep}
Stanislav Fort, Huiyi Hu, and Balaji Lakshminarayanan.
\newblock Deep ensembles: A loss landscape perspective.
\newblock \emph{arXiv preprint arXiv:1912.02757}, 2019.

\bibitem[Gao et~al.(2026)Gao, Cao, Liu, Que, Liu, Guo, et~al.]{gao2026headroom}
Haojia Gao, Yue Cao, Yumin Liu, Haohua Que, Mingkai Liu, Guanqiu Guo, et~al.
\newblock {Selectable Headroom: How Much Best-of-N Can Gain in World Action
  Models and Where to Find It}.
\newblock \emph{arXiv preprint arXiv:2610.37196}, 2026.

\bibitem[Henderson et~al.(2017)Henderson, Islam, Bachman, Pineau, Precup, and
  Meger]{henderson2018matters}
Peter Henderson, Riashat Islam, Philip Bachman, Joelle Pineau, Doina Precup,
  and David Meger.
\newblock {Deep Reinforcement Learning that Matters}.
\newblock \emph{arXiv preprint arXiv:1709.06560}, 2017.

\bibitem[Hoque et~al.(2021)Hoque, Balakrishna, Novoseller, Wilcox, Brown, and
  Goldberg]{hoque2021thrifty}
Ryan Hoque, Ashwin Balakrishna, Ellen Novoseller, Albert Wilcox, Daniel~S.
  Brown, and Ken Goldberg.
\newblock {ThriftyDAgger: Budget-Aware Novelty and Risk Gating for Interactive
  Imitation Learning}.
\newblock \emph{arXiv preprint arXiv:2109.08273}, 2021.

\bibitem[Intelligence et~al.(2025)Intelligence, Black, Brown, Darpinian,
  Dhabalia, Driess, et~al.]{pi2025pi05}
Physical Intelligence, Kevin Black, Noah Brown, James Darpinian, Karan
  Dhabalia, Danny Driess, et~al.
\newblock {$pi_{0.5}$: a Vision-Language-Action Model with Open-World
  Generalization}.
\newblock \emph{arXiv preprint arXiv:2504.16054}, 2025.

\bibitem[Kazemnejad et~al.(2024)Kazemnejad, Aghajohari, Portelance, Sordoni,
  Reddy, Courville, et~al.]{kazemnejad2024vineppo}
Amirhossein Kazemnejad, Milad Aghajohari, Eva Portelance, Alessandro Sordoni,
  Siva Reddy, Aaron Courville, et~al.
\newblock {VinePPO: Refining Credit Assignment in RL Training of LLMs}.
\newblock \emph{arXiv preprint arXiv:2410.01679}, 2024.

\bibitem[Kelly et~al.(2019)Kelly, Sidrane, Driggs-Campbell, and
  Kochenderfer]{kelly2019hgdagger}
Michael Kelly, Chelsea Sidrane, Katherine Driggs-Campbell, and Mykel~J.
  Kochenderfer.
\newblock {HG-DAgger}: Interactive imitation learning with human experts.
\newblock In \emph{IEEE International Conference on Robotics and Automation
  (ICRA)}, 2019.

\bibitem[Kwok et~al.(2025)Kwok, Agia, Sinha, Foutter, Li, Stoica,
  et~al.]{kwok2025robomonkey}
Jacky Kwok, Christopher Agia, Rohan Sinha, Matt Foutter, Shulu Li, Ion Stoica,
  et~al.
\newblock {RoboMonkey: Scaling Test-Time Sampling and Verification for
  Vision-Language-Action Models}.
\newblock \emph{arXiv preprint arXiv:2506.17811}, 2025.

\bibitem[Liu et~al.(2023)Liu, Zhu, Gao, Feng, Liu, Zhu, et~al.]{liu2023libero}
Bo~Liu, Yifeng Zhu, Chongkai Gao, Yihao Feng, Qiang Liu, Yuke Zhu, et~al.
\newblock {LIBERO: Benchmarking Knowledge Transfer for Lifelong Robot
  Learning}.
\newblock \emph{arXiv preprint arXiv:2306.03310}, 2023.

\bibitem[Mandlekar et~al.(2021)Mandlekar, Xu, Wong, Nasiriany, Wang, Kulkarni,
  et~al.]{mandlekar2021robomimic}
Ajay Mandlekar, Danfei Xu, Josiah Wong, Soroush Nasiriany, Chen Wang, Rohun
  Kulkarni, et~al.
\newblock {What Matters in Learning from Offline Human Demonstrations for Robot
  Manipulation}.
\newblock \emph{arXiv preprint arXiv:2108.03298}, 2021.

\bibitem[Mandlekar et~al.(2023)Mandlekar, Nasiriany, Wen, Akinola, Narang, Fan,
  et~al.]{mandlekar2023mimicgen}
Ajay Mandlekar, Soroush Nasiriany, Bowen Wen, Iretiayo Akinola, Yashraj Narang,
  Linxi Fan, et~al.
\newblock {MimicGen: A Data Generation System for Scalable Robot Learning using
  Human Demonstrations}.
\newblock \emph{arXiv preprint arXiv:2310.17596}, 2023.

\bibitem[Menda et~al.(2018)Menda, Driggs-Campbell, and
  Kochenderfer]{menda2019ensembledagger}
Kunal Menda, Katherine Driggs-Campbell, and Mykel~J. Kochenderfer.
\newblock {EnsembleDAgger: A Bayesian Approach to Safe Imitation Learning}.
\newblock \emph{arXiv preprint arXiv:1807.08364}, 2018.

\bibitem[Nakamoto et~al.(2024)Nakamoto, Mees, Kumar, and
  Levine]{nakamoto2024vgps}
Mitsuhiko Nakamoto, Oier Mees, Aviral Kumar, and Sergey Levine.
\newblock {Steering Your Generalists: Improving Robotic Foundation Models via
  Value Guidance}.
\newblock \emph{arXiv preprint arXiv:2410.13816}, 2024.

\bibitem[Oh et~al.(2018)Oh, Guo, Singh, and Lee]{oh2018sil}
Junhyuk Oh, Yijie Guo, Satinder Singh, and Honglak Lee.
\newblock {Self-Imitation Learning}.
\newblock \emph{arXiv preprint arXiv:1806.05635}, 2018.

\bibitem[Patil et~al.(2026)Patil, Biza, Weng, Schmeckpeper, Thomason, Zhang,
  et~al.]{patil2026goldenticket}
Omkar Patil, Ondrej Biza, Thomas Weng, Karl Schmeckpeper, Wil Thomason, Xiaohan
  Zhang, et~al.
\newblock {You've Got a Golden Ticket: Improving Generative Robot Policies With
  A Single Noise Vector}.
\newblock \emph{arXiv preprint arXiv:2603.15757}, 2026.

\bibitem[Peng et~al.(2019)Peng, Kumar, Zhang, and Levine]{peng2019awr}
Xue~Bin Peng, Aviral Kumar, Grace Zhang, and Sergey Levine.
\newblock {Advantage-Weighted Regression: Simple and Scalable Off-Policy
  Reinforcement Learning}.
\newblock \emph{arXiv preprint arXiv:1910.00177}, 2019.

\bibitem[Peters and Schaal(2007)]{peters2007rwr}
Jan Peters and Stefan Schaal.
\newblock Reinforcement learning by reward-weighted regression for operational
  space control.
\newblock In \emph{International Conference on Machine Learning}, 2007.

\bibitem[Rafailov et~al.(2023)Rafailov, Sharma, Mitchell, Ermon, Manning, and
  Finn]{rafailov2023dpo}
Rafael Rafailov, Archit Sharma, Eric Mitchell, Stefano Ermon, Christopher~D.
  Manning, and Chelsea Finn.
\newblock Direct preference optimization: Your language model is secretly a
  reward model.
\newblock In \emph{Advances in Neural Information Processing Systems}, 2023.

\bibitem[Ren et~al.(2024)Ren, Lidard, Ankile, Simeonov, Agrawal, Majumdar,
  et~al.]{ren2024dppo}
Allen~Z. Ren, Justin Lidard, Lars~L. Ankile, Anthony Simeonov, Pulkit Agrawal,
  Anirudha Majumdar, et~al.
\newblock {Diffusion Policy Policy Optimization}.
\newblock \emph{arXiv preprint arXiv:2409.00588}, 2024.

\bibitem[Ross et~al.(2010)Ross, Gordon, and Bagnell]{ross2011dagger}
Stephane Ross, Geoffrey~J. Gordon, and J.~Andrew Bagnell.
\newblock {A Reduction of Imitation Learning and Structured Prediction to
  No-Regret Online Learning}.
\newblock \emph{arXiv preprint arXiv:1011.0686}, 2010.

\bibitem[Schulman et~al.(2015)Schulman, Levine, Moritz, Jordan, and
  Abbeel]{schulman2015trpo}
John Schulman, Sergey Levine, Philipp Moritz, Michael~I. Jordan, and Pieter
  Abbeel.
\newblock {Trust Region Policy Optimization}.
\newblock \emph{arXiv preprint arXiv:1502.05477}, 2015.

\bibitem[Shao et~al.(2024)Shao, Wang, Zhu, Xu, Song, Bi, et~al.]{shao2024grpo}
Zhihong Shao, Peiyi Wang, Qihao Zhu, Runxin Xu, Junxiao Song, Xiao Bi, et~al.
\newblock {DeepSeekMath: Pushing the Limits of Mathematical Reasoning in Open
  Language Models}.
\newblock \emph{arXiv preprint arXiv:2402.03300}, 2024.

\bibitem[Summers and Dinneen(2021)]{summers2021nondeterminism}
Cecilia Summers and Michael~J. Dinneen.
\newblock Nondeterminism and instability in neural network optimization.
\newblock In \emph{International Conference on Machine Learning}, 2021.

\bibitem[Tao et~al.(2024)Tao, Xiang, Shukla, Qin, Hinrichsen, Yuan,
  et~al.]{tao2024maniskill3}
Stone Tao, Fanbo Xiang, Arth Shukla, Yuzhe Qin, Xander Hinrichsen, Xiaodi Yuan,
  et~al.
\newblock {ManiSkill3: GPU Parallelized Robotics Simulation and Rendering for
  Generalizable Embodied AI}.
\newblock \emph{arXiv preprint arXiv:2410.00425}, 2024.

\bibitem[Tian et~al.(2026)Tian, Liu, Zheng, and Liang]{tian2026adapt}
Sibo Tian, Chang Liu, Minghui Zheng, and Xiao Liang.
\newblock {Knowing Where It Matters: Branching Off Demonstrations for On-Policy
  and Corrective Preferences in VLA Post-Training}.
\newblock \emph{arXiv preprint arXiv:2612.13296}, 2026.

\bibitem[Wagenmaker et~al.(2025)Wagenmaker, Nakamoto, Zhang, Park, Yagoub,
  Nagabandi, et~al.]{wagenmaker2025dsrl}
Andrew Wagenmaker, Mitsuhiko Nakamoto, Yunchu Zhang, Seohong Park, Waleed
  Yagoub, Anusha Nagabandi, et~al.
\newblock {Steering Your Diffusion Policy with Latent Space Reinforcement
  Learning}.
\newblock \emph{arXiv preprint arXiv:2506.15799}, 2025.

\bibitem[Wallace et~al.(2024)Wallace, Dang, Rafailov, Zhou, Lou, Purushwalkam,
  Ermon, Xiong, Joty, and Naik]{wallace2024diffusiondpo}
Bram Wallace, Meihua Dang, Rafael Rafailov, Linqi Zhou, Aaron Lou, Senthil
  Purushwalkam, Stefano Ermon, Caiming Xiong, Shafiq Joty, and Nikhil Naik.
\newblock Diffusion model alignment using direct preference optimization.
\newblock In \emph{IEEE/CVF Conference on Computer Vision and Pattern
  Recognition}, 2024.

\bibitem[Yang et~al.(2026)Yang, Wu, Zhang, Wu, Xie, Wang, et~al.]{yang2026sted}
Yuchen Yang, Yue Wu, Shilin Zhang, Wenhao Wu, Xinyi Xie, Rui Wang, et~al.
\newblock {Structured Experience Distillation for VLA Self-Improvement}.
\newblock \emph{arXiv preprint arXiv:2612.12927}, 2026.

\bibitem[Zhang et~al.(2026)Zhang, Zhao, Que, Cheng, Pan, and Zeng]{wise2026}
Chenhao Zhang, Hanyu Zhao, Zihan Que, Hang Cheng, Tengfei Pan, and Long Zeng.
\newblock {WISE}: World-model-guided imagination scheduling for efficient
  post-training of vision-language-action models.
\newblock \emph{arXiv preprint arXiv:2609.03681}, 2026.

\bibitem[Zhang et~al.(2025)Zhang, Yu, Su, and Wang]{zhang2025reinflow}
Tonghe Zhang, Chao Yu, Sichang Su, and Yu~Wang.
\newblock {ReinFlow: Fine-tuning Flow Matching Policy with Online Reinforcement
  Learning}.
\newblock \emph{arXiv preprint arXiv:2505.22094}, 2025.

\bibitem[Zhu et~al.(2020)Zhu, Wong, Mandlekar, Mart{\'\i}n-Mart{\'\i}n, Joshi,
  Lin, et~al.]{zhu2020robosuite}
Yuke Zhu, Josiah Wong, Ajay Mandlekar, Roberto Mart{\'\i}n-Mart{\'\i}n,
  Abhishek Joshi, Kevin Lin, et~al.
\newblock {robosuite: A Modular Simulation Framework and Benchmark for Robot
  Learning}.
\newblock \emph{arXiv preprint arXiv:2009.12293}, 2020.

\end{thebibliography}
}

\clearpage
\appendix
\section{The truncated linear weight and a \texorpdfstring{$\chi^2$}{chi-squared} trust region}
\label{app:chi2}
At a state with candidates $a_1,\dots,a_K$ drawn from the anchor $\rho$ (here $\rho_i=1/K$) and group-relative advantages $A_i$, not all equal, with $\sum_i\rho_iA_i=0$, consider
\[
\max_{w\in\Delta_K}\ \sum_i w_iA_i\quad\text{s.t.}\quad \sum_i \frac{(w_i-\rho_i)^2}{\rho_i}\le\epsilon .
\]
The objective is linear, the feasible set is convex, and $w=\rho$ is strictly feasible for $\epsilon>0$, so the KKT conditions are necessary and sufficient. Let $\lambda>0$ be the multiplier of the trust region (active whenever $\epsilon$ is below the radius of the unconstrained maximizer), $\nu$ that of $\sum_iw_i=1$, and $\mu_i\ge0$ those of $w_i\ge0$. Stationarity, $A_i-2\lambda(w_i-\rho_i)/\rho_i-\nu+\mu_i=0$, with complementary slackness gives
\[
w_i^\star=\rho_i\Bigl[1+\frac{A_i-\nu}{2\lambda}\Bigr]_+=\frac{\rho_i}{2\lambda}\,(A_i-\tau)_+,\qquad \tau=\nu-2\lambda,
\]
with $\nu$ and $\lambda$ fixed by normalization and by $\chi^2(w^\star\Vert\rho)=\epsilon$.
\emph{Small radius.} If no weight is truncated, normalization gives $\nu=\sum_i\rho_iA_i=0$ and $w_i^\star=\rho_i(1+\eta A_i)$ with $\eta=1/(2\lambda)=\sqrt{\epsilon/\sum_i\rho_iA_i^2}$: the change is linear in $A$, and candidates with negative advantage keep a positive, reduced weight.
\emph{Larger radius.} Once truncation is active, $\nu\neq0$ in general, and the threshold $\tau$ rises with $\epsilon$ towards $\max_iA_i$. Every solution is a truncated linear weight $\rho_i(A_i-\tau)_+$ up to normalization.
\emph{Where $\max(A,0)$ sits.} The normalized weight $w_i^+=\rho_i\max(A_i,0)/\sum_j\rho_j\max(A_j,0)$ is the member with $\tau=0$, that is $\nu=2\lambda$ and $\lambda=\tfrac12\sum_j\rho_j\max(A_j,0)$. It satisfies the KKT conditions, and is therefore optimal, exactly for the radius
\[
\epsilon^+=\chi^2(w^+\Vert\rho)=\frac{\sum_i\rho_i\max(A_i,0)^2}{\bigl(\sum_i\rho_i\max(A_i,0)\bigr)^2}-1,
\]
which depends on the state; for any other radius it is not the solution. For example, with $A=(-1,0,1)$ and uniform $\rho$, $\epsilon^+=2$; at $\epsilon=0.1$ the solution is $w^\star\approx(0.204,\,0.333,\,0.462)$, and the normalized $\max(A,0)$, $(0,0,1)$, is infeasible ($\chi^2=2>0.1$).
Two further differences separate our objective from a fixed trust-region step: the weight $\max(\hat A,0)$ in Eq.~\eqref{eq:objective} is not normalized per state, so a state's total weight is proportional to $\sum_i\max(\hat A_i,0)$ and groups with a larger spread of advantages count more; and $\hat A$ is a Monte-Carlo estimate. We therefore do not present $\max(A,0)$ as the solution of one trust-region problem, but as a truncated linear member of the reward- and advantage-weighted regression family~\citep{peters2007rwr,peng2019awr} whose threshold, rather than radius, is fixed: candidates below the group mean receive no weight. Under a KL penalty with temperature $\beta$ the same Lagrangian argument yields $w_i\propto\rho_i\exp(A_i/\beta)$, the weight of advantage-weighted regression and of StED. The zero-sum loss of Eq.~\eqref{eq:zs} uses the same target $q^\star_i\propto\max(A_i,0)$ but expresses it as a preference among siblings relative to a frozen reference, so its gradient does not pull the student towards the candidates' mixture; to first order the equal-weight component vanishes.

\section{Tasks, policies and budgets}
\label{app:tasks}
\paragraph{RoboMimic.} Transport and Tool Hang with low-dimensional observations, starting from the released Diffusion Policy checkpoints: for Transport the checkpoint trained on the multi-human (MH) demonstrations, for Tool Hang the one trained on the proficient-human (PH) demonstrations; the demonstration anchor uses the same data. Selection of learning rate, steps, $\beta$, demonstration weight, ticket and temperature uses development starts 200000--200999, with one exception: the same-budget Transport recipes (learning rate and training steps for \method{}, learning rate for StED) were chosen among about ten configurations evaluated on the reported starts. For \method{}, the chosen run scores 78.6\%, while four other runs of the same configuration average 77.7\%, so this choice raises the same-budget Transport number by about 0.3 points; we will repeat this selection on the development starts. The reported numbers use starts 100000--100999. On Tool Hang each final arm is evaluated twice and averaged per episode; the base is the average of three evaluations. Same budget on Tool Hang: 22.4M simulator steps for \method{}; StED uses the same states and the same number of continuations; Golden Ticket uses 368 tickets with successive halving (22.6M steps). Large budget: twice as many new states for both \method{} and StED, twice as many tickets for Golden Ticket.
\paragraph{robosuite / MimicGen.} Three Piece Assembly D2 with an image-based diffusion policy trained on MimicGen data; five seeds; \Reconcile{} with two DAgger rounds and a 50\% demonstration share; held-out starts 600000--600999. The same budget is 2.21M simulator steps. Folding the four extra seeds into simulation for StED (about ten times the simulation) gives it $+0.4$ points.
\paragraph{ManiSkill3.} The official diffusion-policy baseline (state observations, 100 demonstrations) for PegInsertionSide and StackCube, five seeds each. On PegInsertionSide we start from the seed with the best development score; all baselines start from the same seed, and selecting this start accounts for about 2 of the original 13.1-point margin against a different start. Same budget: 38.0M steps (PegInsertionSide) and 10.6M (StackCube); four-times budget: 152M and 42.5M.
\paragraph{LIBERO-90.} We evaluated the released $\pi_{0.5}$ LIBERO checkpoint on all 90 tasks with the 50 official initial states and included every task with success between 10\% and 80\% (inclusive). The rule was fixed when 70 of the 90 base evaluations had finished; it yields 14 tasks (2, 12, 14, 28, 29, 30, 38, 59, 60, 64, 70, 77, 79, 82; base 16--76\%). Under the uniform rule we adopted later for all benchmarks (run the full method when $10\%\le p<90\%$), three more tasks qualify (20, 50, 54; 86--88\%), which are not part of this version; per-task LoRA fine-tuning; 100 test starts per task. Same budget: 800 episodes per task (100 training starts $\times$ 8 tickets); large budget: 1{,}600 episodes.
\paragraph{Peg-insertion clearances.} Variants of PegInsertionSide that change only the hole clearance (12, 3, 1, 0.5\,mm), with a closed-loop privileged expert that succeeds from the start in 16/16, 16/16, 12/16 and 5/16 episodes and can take over from any intermediate state; 1{,}000 expert demonstrations per clearance, five seeds, CPU physics with scene rebuild and deterministic prefix replay for forking.

\section{Compute accounting}
\label{app:compute}
Counting simulation, training of all extra seeds and the selection of the starting seed, \method{}'s same-budget runs on ManiSkill3 cost 2.9 GPU-hours (StackCube) and 10.1 GPU-hours (PegInsertionSide), against 4.8 and 17.0 GPU-hours for the baselines' four-times runs; \method{} at the same budget (90.8\%, 40.8\%) is above the best baseline at four times the budget (85.7\%, 27.9\%).

\section{LIBERO-90 per-task results}
\label{app:libero}
\begin{table}[h]
\centering\small
\caption{LIBERO-90, 14 tasks, $\pi_{0.5}$, 100 test starts per task. Same budget: training on episode-level noise groups (N$^{\mathrm{ep}}$, 8 tickets per start) versus Golden Ticket with 8 tickets (GT8). Large budget: N$^{\mathrm{ep}}$ plus a ticket re-searched on the trained model versus Golden Ticket with 16 tickets (GT16).}
\label{tab:libero}
\setlength{\tabcolsep}{3.5pt}
\begin{tabular}{@{}rccccc@{}}
\toprule
Task & Base & GT8 & N$^{\mathrm{ep}}$ & GT16 & N$^{\mathrm{ep}}$+ticket \\
\midrule
2 & 60 & 69 & 67 & 88 & 79 \\
12 & 53 & 84 & 90 & 84 & 97 \\
14 & 32 & 62 & 72 & 62 & 79 \\
28 & 31 & 59 & 45 & 59 & 45 \\
29 & 74 & 76 & 83 & 76 & 84 \\
30 & 65 & 76 & 72 & 76 & 83 \\
38 & 26 & 39 & 40 & 39 & 41 \\
59 & 17 & 64 & 70 & 64 & 81 \\
60 & 56 & 74 & 64 & 83 & 77 \\
64 & 45 & 55 & 57 & 70 & 71 \\
70 & 66 & 61 & 68 & 67 & 67 \\
77 & 16 & 55 & 67 & 55 & 92 \\
79 & 32 & 91 & 89 & 91 & 100 \\
82 & 43 & 45 & 47 & 57 & 33 \\
\midrule
Mean & 44.0 & 65.0 & 66.5 & 69.4 & 73.5 \\
\bottomrule
\end{tabular}
\end{table}

\end{document}